\pdfoutput=1
\documentclass[journal]{IEEEtran}

\newif\ifanonymous
\anonymousfalse 

\usepackage[T1]{fontenc}
\usepackage[utf8]{inputenc}

\usepackage{amsmath,amssymb,amsthm,mathtools,bm}
\usepackage{graphicx}
\usepackage{booktabs,multirow,array}
\usepackage{stfloats}

\usepackage{enumitem}
\usepackage{algorithm}
\usepackage{algpseudocode}
\usepackage{cite}
\usepackage{url}
\usepackage[hidelinks]{hyperref}

\newtheorem{definition}{Definition}
\newtheorem{theorem}{Theorem}
\newtheorem{proposition}{Proposition}

\newtheorem{remark}{Remark}
\ifanonymous
\else
\fi


\begin{document}

\title{ChassisHarness: Physics-Aware Safe Coordination of Autonomous Driving and Intelligent Chassis}

\ifanonymous
  \author{}
\else
  \author{Yuan~Ji, Ruihai~Ma, Junzhi~Zhang, and~Chen~Lv, \IEEEmembership{Senior Member, IEEE}%
  \thanks{This work has been submitted to the IEEE for possible publication. Copyright may be transferred without notice, after which this version may no longer be accessible.}%
  \thanks{Corresponding author: Chen Lv (e-mail: lyuchen@ntu.edu.sg).}%
  \thanks{Yuan Ji and Chen Lv are with the School of Mechanical and Aerospace Engineering, Nanyang Technological University, Singapore 639798.}%
  \thanks{Ruihai Ma and Junzhi Zhang are with the School of Vehicle and Mobility, Tsinghua University, Beijing 100084, China (e-mail: marh@mail.tsinghua.edu.cn).}}
\fi

\maketitle

\begin{abstract}
Autonomous driving (AD) stacks and over-actuated intelligent chassis systems remain structurally decoupled: upstream planners typically generate kinematic paths under nominal road-adhesion assumptions, whereas downstream chassis actuators (active front steering (AFS), direct yaw-moment control (DYC), anti-lock braking systems (ABS), and active suspension) must jointly contend for a coupled tire friction circle. Although foundation-model driving agents promise predictive semantic reasoning, generic software harnesses based on schema checks and fixed timeouts cannot bound nonlinear tire dynamics under visual hallucinations or heavy-tailed inference delays. To bridge this gap, this paper proposes \emph{ChassisHarness}, a physics-aware control-theoretic harness framework instantiating $\text{Agent}=\text{Model}+\text{Harness}+\text{Skills}$ across decoupled timescales for AD--chassis coordination. Its deterministic safety kernel unifies four orthogonal pillars---capability estimation, control barrier filtering, dwell-time switching stability, and latency-aware fallback---while publishing real-time physical capability envelopes upward to ground semantic replanning. Closed-loop stability and safety are validated in CarSim co-simulation, including live open-weight LLM trials. Under inference stalls, visual hallucinations, and brake degradation, ChassisHarness eliminates vehicle spin-outs ($0/60$ versus $40.0\%\text{--}70.0\%$ without a harness), achieves collision-free, in-lane passage across all paired benchmarks where reactive safety filters drift off-lane, and remains non-intrusive on nominal dry asphalt.
\end{abstract}


\section{Introduction}
\label{sec:intro}

\IEEEPARstart{M}{odern} intelligent vehicles exhibit a persistent architectural divide between upper-level autonomous driving (AD) decision making and lower-level chassis motion control. Upstream planning modules predominantly generate kinematic trajectories under nominal dry-road friction assumptions, whereas downstream chassis actuators (active front steering (AFS), direct yaw-moment control (DYC), active suspension, and wheel-end anti-lock braking systems (ABS)) must jointly contend for a single, shrinking combined-slip tire friction circle $\sqrt{F_x^2 + F_y^2} \le \mu F_z$~\cite{pacejka2012tire,rajamani2011vehicle,doumiati2013integrated}. When encountering sudden black-ice patches, split-$\mu$ surfaces, or partial actuator degradation, this unidirectional cascade breaks down: upstream planners remain blind to wheel-end tire saturation and yaw-moment deficits, while purely reactive chassis stabilizers, even with formal safety filters, cannot shift deceleration onto earlier high-$\mu$ straight segments and must sacrifice steering authority to prevent spin-out, causing lane departure~\cite{brown2017safe,alsterda2019contingency}.

Embodied foundation models and vision-language driving agents~\cite{tian2024drivevlm,mao2024agentdriver,wen2024dilu,sima2024drivelm} offer a compelling path to predictive semantic reasoning within the multi-timescale decomposition $\text{Agent} = \text{Model} + \text{Harness} + \text{Skills}$~\cite{ahn2022saycan}. However, coupling asynchronous large language models (LLMs) or vision-language models (VLMs) with handling-limit chassis dynamics exposes three physical failure modes that generic software harnesses (schema validators and fixed timeouts) cannot bound: semantic hallucinations on adverse low-adhesion surfaces can misclassify glossy black ice as damp asphalt ($\hat{\mu}_{\mathrm{vis}} \gg \mu^{\mathrm{true}}$) and command infeasible curve-entry speeds; heavy-tailed inference delays ($250\text{--}1200\,\text{ms}$) and transient stalls evolve orders of magnitude more slowly than low-$\mu$ yaw divergence, causing late braking or stale lane-change references; and unregulated discrete switching across driving skills near the tire-force peak induces abrupt yaw-moment jumps and premature ABS cycling~\cite{liberzon2003switching}. Resolving the tension between preview efficiency and handling-limit safety therefore requires a control-theoretic interface that lets semantic models improve foresight without ever becoming a single point of safety failure.

To this end, we introduce \textbf{ChassisHarness}, a physics-aware coordination framework built on strict \emph{role separation}: physical invariance is guaranteed independently by a deterministic control-theoretic safety kernel ($\mathcal{H}$), while the asynchronous semantic model ($\mathcal{M}$) is structurally prohibited from commanding wheel torques and instead provides predictive skill orchestration grounded in real-time chassis capability envelopes. Table~\ref{tab:positioning} positions ChassisHarness against existing chassis and agentic paradigms. Our main contributions are threefold:
\begin{enumerate}[leftmargin=1.4em]
  \item \textbf{Bidirectional Four-Layer ChassisHarness Architecture:} A decoupled multi-timescale hierarchy uniting asynchronous System~2 (S2) semantic orchestration, the physics-aware safety kernel ($\mathcal{H}$), verified System~1 (S1) chassis skills with fault-tolerant vehicle motion control (VMC) allocation, and non-overridable System~0 (S0) wheel-end ABS veto via real-time capability envelopes $\mathcal{E}(t)$ and bottom-up yaw-moment deficit telemetry.
  \item \textbf{Control-Theoretic Four-Pillar Harness:} A unified safety kernel integrating dual-horizon capability boundaries (Proposition~\ref{prop:cap_sound}), phase-plane $(\beta,r)$ control barrier function (CBF) forward invariance (Theorem~\ref{thm:cbf}), minimum dwell-time switching with monotonic Lyapunov overrides and bumpless transfer (Proposition~\ref{prop:mdt}), and latency--instability timing windows (Proposition~\ref{prop:timing}), yielding end-to-end closed-loop safety under stalls and hallucinations (Theorem~\ref{thm:closed_loop}).
  \item \textbf{Multi-Body, Statistical, and Live LLM Validation:} Systematic evaluation in 27-DOF CarSim~2019.0 co-simulation spanning failure-mode ablations, zero-retuning speed and curvature sweeps, leave-one-out pillar checks, $10$-seed Monte Carlo latency trials, and live open-weight LLM audits (Gemma~4~E4B~\cite{gemma2026gemma4} and Qwen3-8B~\cite{yang2025qwen3}), empirically isolating the role separation between reactive invariance and early pre-slowing.
\end{enumerate}

Section~\ref{sec:related} reviews related work; Section~\ref{sec:arch} presents the vehicle model, architecture, and S0/S1 layers; Section~\ref{sec:harness} derives the Harness pillars and safety guarantees; Section~\ref{sec:eval} reports CarSim and live LLM results; and Section~\ref{sec:concl} concludes.

\begin{table*}[t]
  \centering
  \caption{Methodological Positioning of ChassisHarness Relative to Existing Paradigms}
  \label{tab:positioning}
  \scriptsize
  \setlength{\tabcolsep}{3.0pt}
  \begin{tabular}{@{}lllll@{}}
    \toprule
    \textbf{Paradigm} & \textbf{Semantic Preview} & \textbf{Physical Invariance} & \textbf{Async Latency Resilience} & \textbf{Model/Fault Modularity} \\
    \midrule
    \textbf{ChassisHarness (Ours)} & \textbf{High (grounded in $\mathcal{E}(t)$)} & \textbf{Formal (4 orthogonal pillars)} & \textbf{Bounded ($T_{\mathrm{instab}}$ timing window)} & \textbf{High (Model/Harness/S1 decoupled)} \\
    Cascaded VMC / ABS~\cite{doumiati2013integrated,chen2012fast} & None (reactive post-slip) & High (single-mode bounds) & Deterministic ($\le 10\,\text{ms}$) & Medium (rule explosion under faults) \\
    Monolithic End-to-End~\cite{hwang2024emma} & Implicit (data-dependent) & None (black-box policy) & Coupled in single inference loop & Low (requires policy retraining) \\
    Embodied Dual-System~\cite{tian2024drivevlm,ahn2022saycan} & High (VLM/LLM reasoning) & Software schema/timeout only & Vulnerable to stalls/hallucination & High (modular skill library) \\
    Safety Filters (PSF/CBF)~\cite{ames2019control,wabersich2021predictive} & None (tracks given ref.) & High (forward-invariant sets) & Primarily synchronous reference & High (dynamics-based filter) \\
    \bottomrule
  \end{tabular}
\end{table*}

\section{Related Work}
\label{sec:related}

Coordinating semantic autonomous driving decisions with handling-limit chassis actuation sits at the intersection of four research thrusts. In this section, we review integrated chassis control and friction estimation (Section~\ref{sec:rel_vmc}), formal safety filters and reachability analysis (Section~\ref{sec:rel_cbf}), foundation-model driving agents (Section~\ref{sec:rel_llm}), and switched-system stability for multi-mode vehicle control (Section~\ref{sec:rel_switch}), highlighting why none of these paradigms alone resolves asynchronous semantic-to-chassis coupling.

\subsection{Integrated Chassis Control, Friction Estimation, and Allocation}
\label{sec:rel_vmc}
Coordinated control across AFS, DYC, braking, and active suspension has long formed the backbone of vehicle handling stability~\cite{pacejka2012tire,rajamani2011vehicle,doumiati2013integrated,yin2025generalized}. To distribute virtual force/moment demands across redundant over-actuated corners, optimization-based control allocation~\cite{johansen2013control}, and specifically fast box-constrained quadratic programming for electric ground vehicles~\cite{chen2012fast}, enables explicit tire friction-circle weighting and energy efficiency. At the handling limits, predictive active steering~\cite{falcone2007predictive}, stabilizing MPC~\cite{beal2013model}, safe driving envelopes in the $(\beta, r)$ plane~\cite{brown2017safe}, and hierarchical adaptive tire-force utilization~\cite{dallas2023hierarchical} extend operating envelopes onto low-$\mu$ ice. Online tire-road friction coefficient estimation has similarly progressed from slip-slope observers and intelligent tires~\cite{yang2022survey} to PMSM sensorless drive torque observers~\cite{zhang2023tire} and fault-tolerant multi-model ensembles~\cite{wang2024fault}. Under actuator degradation, fault-tolerant stability schemes further combine active steering and direct yaw-moment coordination with finite-time constraint recovery~\cite{ji2023fault}, stochastic MPC with robust fault estimation for four-wheel independent drive vehicles~\cite{lu2024four}, and adaptive neural control under dynamic output constraints~\cite{qiu2026adaptive}. Crucially, however, classical VMC and estimation architectures operate purely reactively after slip excitation occurs; unlike ChassisHarness, they cannot couple bottom-up asymmetric capability telemetry with upstream semantic preview to slow down ahead of visible hazards.

\subsection{Control Barrier Functions, Safety Filters, and Reachability}
\label{sec:rel_cbf}
Control Barrier Functions (CBFs)~\cite{wieland2007constructive,ames2017control,ames2019control} and their high-order extensions~\cite{xiao2022highorder} furnish constructive, minimally invasive quadratic programs (CBF-QPs) that enforce forward invariance of safe state sets. Within learning-based control~\cite{hewing2020learning}, Predictive Safety Filters (PSFs)~\cite{wabersich2021predictive} and contingency MPC~\cite{alsterda2019contingency} certify or branch learned policies against nonlinear dynamics and friction uncertainty. Complementarily, set-based reachability via Hamilton--Jacobi PDEs~\cite{bansal2017hamilton} or zonotopic abstractions~\cite{althoff2014online,klischat2023falsifying} provides formal verification over drivable areas and traffic participants. Despite strong invariance properties, prior safety filters universally assume synchronous, non-stalling reference updates and nominal actuator authority; they neither govern discrete skill switching stability nor emit structured physical rejection codes upward to steer upstream foundation models.

\subsection{Foundation Models and Embodied Agents in Autonomous Driving}
\label{sec:rel_llm}
Inspired by robotic affordance grounding such as SayCan~\cite{ahn2022saycan}, foundation-model AD frameworks integrate LLMs and VLMs across reasoning, planning, and trajectory generation: LanguageMPC~\cite{sha2023languagempc} adapts MPC cost/weight matrices via LLM reasoning, Agent-Driver~\cite{mao2024agentdriver} orchestrates tool libraries and memory, DiLu~\cite{wen2024dilu} couples closed-loop reasoning with reflection, DriveVLM~\cite{tian2024drivevlm} and DriveLM~\cite{sima2024drivelm} introduce chain-of-thought and graph visual QA pipelines, Drive-as-You-Speak~\cite{cui2024drive} aligns semantic intent, and EMMA~\cite{hwang2024emma} maps camera observations end-to-end in multimodal space. Recent open-weight edge models such as Qwen3~\cite{yang2025qwen3} and Gemma~4~\cite{gemma2026gemma4} shrink inference latency toward sub-second regimes. Yet as observed in closed-loop driving benchmarks, even lightweight $4\text{B}\text{--}8\text{B}$ models exhibit $250\text{--}1100\,\text{ms}$ latency variance and remain susceptible to surface misclassification, motivating ChassisHarness's strict architectural separation between semantic proposal ($\mathcal{M}$) and physical certification ($\mathcal{H}$).

\subsection{Switched-System Stability in Multi-Mode Chassis Control}
\label{sec:rel_switch}
Orchestrating heterogeneous driving skills (cruising, pre-braking, obstacle avoidance, split-$\mu$ stabilization, and emergency fallback) induces a hybrid switched system where fast chattering near the tire friction peak destabilizes even individually stable modes~\cite{liberzon2003switching}. Average dwell-time (ADT) theory~\cite{hespanha1999stability} bounds switched input-to-state stability (ISS) when mode residence exceeds a dwell threshold. ChassisHarness integrates minimum dwell-time arbitration with monotonic Lyapunov safety overrides and convex bumpless command blending to guarantee smooth, ISS-preserving transitions across all chassis operating modes.

\begin{figure*}[t]
  \centering
  \includegraphics[width=0.9\textwidth]{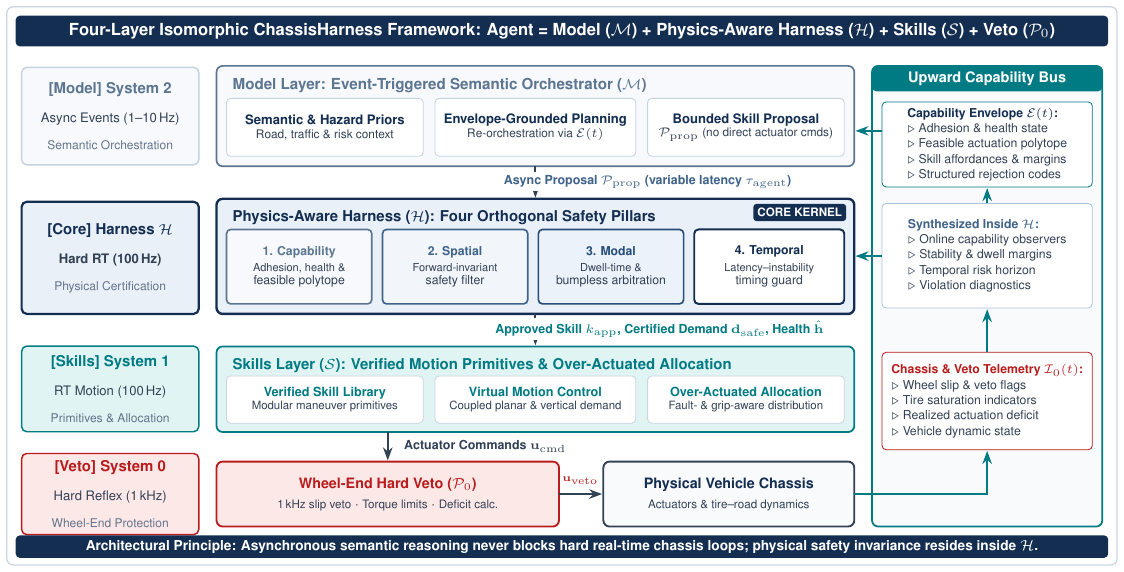}
  \caption{Four-layer isomorphic ChassisHarness architecture mapping $\text{Agent}=\text{Model}+\text{Harness}+\text{Skills}$ across decoupled timescales with bottom-up S0 $\Delta M_{z,\mathrm{deficit}}$ telemetry and bidirectional capability-envelope feedback $\mathcal{E}(t)$.}
  \label{fig:arch}
\end{figure*}

\section{System Modeling and Four-Layer ChassisHarness Architecture}
\label{sec:arch}

To establish a rigorous basis for cross-domain coordination, this section formulates the underlying vehicle dynamics and the proposed hierarchical system architecture. Specifically, Section~\ref{sec:plant} defines the control-oriented nonlinear vehicle and combined-slip tire model (used internally by the Harness), Section~\ref{sec:four_layer} specifies the four-layer ChassisHarness decomposition and bidirectional information contracts, and Section~\ref{sec:s0_s1} details the wheel-end veto reflex together with the skill library and fault-tolerant VMC allocator.

\subsection{Control-Oriented Vehicle and Combined-Slip Tire Model}
\label{sec:plant}
We model the ego vehicle on a smooth Frenet-parameterized road $\mathcal{R}$ parameterized by arc length $s$, lateral deviation $e_y$, heading error $e_\psi$, and curvature $\kappa(s)$. For Harness Jacobian derivation and VMC allocation, we adopt a control-oriented planar four-wheel state vector $\mathbf{x} = [X, Y, \psi, v_x, v_y, r, \omega_1, \dots, \omega_4]^\top \in \mathbb{R}^{10}$, comprising global pose $(X,Y,\psi)$, body-frame longitudinal/lateral velocities $(v_x,v_y)$, yaw rate $r$, and four wheel angular speeds $\omega_i$ ($i\in\mathcal{W}=\{1,2,3,4\}$ for FL, FR, RL, RR). Vehicle sideslip angle is $\beta = \arctan2(v_y, \max(v_x, 1.0))$. The planar equations of motion are:
\begin{align}
  \dot{v}_x &= v_y r + \frac{1}{m}\sum_{i=1}^4 F_{x,i}^{(b)}, \nonumber\\
  \dot{v}_y &= -v_x r + \frac{1}{m}\sum_{i=1}^4 F_{y,i}^{(b)}, \label{eq:vx_vy}\\
  \dot{r} &= \frac{1}{I_z}\Big[l_f\big(F_{y,1}^{(b)}{+}F_{y,2}^{(b)}\big) - l_r\big(F_{y,3}^{(b)}{+}F_{y,4}^{(b)}\big) \nonumber\\
  &\qquad\quad + \sum_{i=1}^4 (-y_i) F_{x,i}^{(b)}\Big], \label{eq:r}
\end{align}
where $y_i \in \{+t_w/2, -t_w/2, +t_w/2, -t_w/2\}$ denote wheel lateral coordinates, and $(F_{x,i}^{(b)}, F_{y,i}^{(b)})$ are body-frame tire forces rotated by front steer angle $\delta_{\mathrm{act}}$ for $i\in\{1,2\}$. Wheel spin and first-order actuator lag dynamics follow:
\begin{equation}
  \begin{aligned}
    I_w\dot{\omega}_i &= T_{w,i}^{\mathrm{act}} - R_w F_{x,i}, \\
    \tau_\delta \dot{\delta}_{\mathrm{act}} &= \delta_{\mathrm{cmd}} - \delta_{\mathrm{act}} \quad (\text{rate-limited at }\dot{\delta}_{\max}), \\
    \tau_T \dot{T}_{w,i}^{\mathrm{act}} &= h_i^{\mathrm{true}} T_{w,i}^{\mathrm{veto}} - T_{w,i}^{\mathrm{act}},
  \end{aligned}
  \label{eq:actuators}
\end{equation}
where $h_i^{\mathrm{true}} \in (0, 1]$ represents hidden actuator health degradation.

At each corner, tire longitudinal and lateral forces are coupled by the combined-slip friction circle~\cite{pacejka2012tire}:
\begin{equation}
  \sqrt{F_{x,i}^2 + F_{y,i}^2} \le \mu_i^{\mathrm{true}} F_{z,i}, \qquad i\in\mathcal{W},
  \label{eq:tire_forces}
\end{equation}
where vertical load $F_{z,i}$ reflects dynamic load transfer plus active suspension modulation $\Delta F_{z,i}^{\mathrm{susp}}$, and peak force utilization occurs near nominal longitudinal slip $\lambda_{\mathrm{pk}}$ and slip angle $\alpha_{\mathrm{pk}}$. For small slip angles ($|\alpha_i| \ll \alpha_{\mathrm{pk}}$), the Harness approximates front and rear axle cornering stiffnesses linearly in vertical load and estimated adhesion via a normalized stiffness gain $\tilde{c}_0$:
\begin{equation}
  C_f = \tilde{c}_0 \hat{\mu}_{\mathrm{now}} (F_{z,1}+F_{z,2}), \qquad
  C_r = \tilde{c}_0 \hat{\mu}_{\mathrm{now}} (F_{z,3}+F_{z,4}).
  \label{eq:corner_stiff}
\end{equation}
In all closed-loop experiments (Section~\ref{sec:eval}), this control-oriented model is retained strictly inside $\mathcal{H}$ and S1, whereas the ground-truth vehicle dynamics are simulated by a high-fidelity 27-DOF CarSim~2019.0 C-Class Hatchback multi-body solver featuring independent front and rear suspension compliance, nonlinear combined-slip tire tables, and a two-dimensional split-$\mu$ road friction map. Ground-truth road friction $\mu_i^{\mathrm{true}}$ and actuator health $h_i^{\mathrm{true}}$ remain strictly hidden from S2 and $\mathcal{H}$.

\subsection{Four-Layer Isomorphic Architecture and Bidirectional Contracts}
\label{sec:four_layer}
As illustrated in Fig.~\ref{fig:arch}, ChassisHarness maps the embodied decomposition $\text{Agent}=\text{Model}+\text{Harness}+\text{Skills}$ onto four decoupled layers $\mathcal{A}=(\mathcal{M},\mathcal{H},\mathcal{S},\mathcal{P}_0)$ operating across distinct timescales. At the top layer, the asynchronous semantic orchestrator $\mathcal{M}$ (System~2, $1\text{--}10\,\text{Hz}$, compatible with edge foundation models such as Gemma~4~\cite{gemma2026gemma4} or Qwen3~\cite{yang2025qwen3}) fuses visual road priors with the latest capability envelope $\mathcal{E}(t)$ to emit a bounded skill proposal $\mathcal{P}_{\mathrm{prop}} = (k_{\mathrm{prop}}, v_{\mathrm{tgt}}, e_{y,\mathrm{ref}}, W_{\mathrm{cor}}, \mathbf{w}, T_{\mathrm{ttl}})$, while being structurally prohibited from commanding wheel torques. Below $\mathcal{M}$, the deterministic safety kernel $\mathcal{H}$ ($100\,\text{Hz}$) mediates every incoming proposal across capability, temporal, modal, and spatial checks (Section~\ref{sec:harness}) without blocking on upstream inference. Downstream, the skills layer $\mathcal{S}$ (System~1, $100\,\text{Hz}$) executes five verified chassis control primitives (Table~\ref{tab:skills}) coupled with a fault- and saturation-tolerant four-wheel VMC box-QP allocator. Finally, the wheel-end hard veto layer $\mathcal{P}_0$ (System~0, $1\,\text{kHz}$) enforces non-overridable hysteretic ABS/TCS protection and streams wheel slips $\bm{\lambda}$, ABS and saturation flags $(\mathbf{b}_{\mathrm{ABS}}, \mathbf{b}_{\mathrm{sat}})$, and realized yaw-moment deficit $\Delta M_{z,\mathrm{deficit}} = M_{z,\mathrm{req}} - \sum_{i\in\mathcal{W}}(-y_i)F_{x,i}^{(b)}$ upward to $\mathcal{H}$. Whenever $\mathcal{H}$ detects speed infeasibility, actuator degradation, yaw-moment deficit, ABS saturation, dwell-time locking, CBF intervention, or timing breaches, it embeds structured rejection codes inside $\mathcal{E}(t)$ to guide subsequent S2 replanning.

To avoid synchronous inference bottlenecks, $\mathcal{M}$ executes asynchronously on an isolated process or remote edge host and is invoked only upon semantic or physical events: the arrival of a new visual prior or obstacle detection, a contraction exceeding $15\%$ in safe curve speed $v_{\mathrm{safe}}$, detected actuator degradation ($\min_i \hat{h}_i < 0.70$), non-empty rejection codes $\mathcal{C}_{\mathrm{rej}}(t)$, or a low-rate $1\text{--}2\,\text{Hz}$ supervisory heartbeat. Each invocation receives a compact structured summary of the Frenet state $(s, e_y, v_x, \kappa_{\mathrm{ahead}})$, visual prior, and six-tuple capability envelope $\mathcal{E}(t)$ (Definition~\ref{def:envelope}), and returns a bounded proposal $\mathcal{P}_{\mathrm{prop}}$ with $k_{\mathrm{prop}}\in\Sigma$, $v_{\mathrm{tgt}}\in[0,25]\,\text{m/s}$, and $e_{y,\mathrm{ref}}\in[-2.5,2.5]\,\text{m}$. Any inference stall, communication drop, malformed output, or optimistic speed hallucination is absorbed deterministically by $\mathcal{H}$ without interrupting the real-time chassis loop.

\subsection{System 0 Hard Veto and System 1 Skills / VMC Allocator}
\label{sec:s0_s1}
At the wheel-end layer, S0 monitors each wheel slip $\lambda_i$: ABS engages upon exceeding peak braking slip ($\lambda_i < -\lambda_{\mathrm{pk}}$) and releases with half-peak hysteresis ($\lambda_i > -\tfrac{1}{2}\lambda_{\mathrm{pk}}$), clamping braking torque to $T_{w,i}^{\mathrm{veto}} = \max(T_{w,i}^{\mathrm{cmd}}, -\rho_{\mathrm{rel}}T_{b,\max})$. Downstream of $\mathcal{H}$, the approved skill $k_{\mathrm{app}}$ computes virtual chassis demand $\mathbf{d}_{\mathrm{virt}} = (\delta_{\mathrm{des}}, a_{x,\mathrm{des}}, M_{z,\mathrm{des}}, \Delta\mathbf{F}_{z,\mathrm{susp}})$ via curvature feedforward with understeer compensation, lookahead $(e_y, e_\psi, \beta)$ feedback, friction-capped yaw-rate tracking, and zero-sum active suspension load shaping (Table~\ref{tab:skills}).

After Harness CBF filtering yields $\mathbf{d}_{\mathrm{safe}} = (\delta^*, a_x^*, M_z^*)$, S1 allocates four-wheel longitudinal forces $\mathbf{f}_x \in [\mathbf{f}_{\min}, \mathbf{f}_{\max}]$ via the strictly convex box-QP~\cite{chen2012fast}:
\begin{equation}
  \begin{aligned}
    \min_{\mathbf{f}_x \in [\mathbf{f}_{\min}, \mathbf{f}_{\max}]} \;&\frac{1}{2}\mathbf{f}_x^\top \big(\mathbf{B}^\top \mathbf{W} \mathbf{B} + \mathbf{R}_{\mathrm{reg}}\big)\mathbf{f}_x \\
    &- \big(\mathbf{B}^\top \mathbf{W} \mathbf{d}_{\mathrm{tgt}}\big)^\top \mathbf{f}_x,
  \end{aligned}
  \label{eq:vmc_qp}
\end{equation}
where $\mathbf{B} = [\mathbf{1}_4^\top;\; -\mathbf{y}_w^\top] \in \mathbb{R}^{2\times 4}$, $\mathbf{d}_{\mathrm{tgt}}=[m a_x^*, M_z^*]^\top$, $\mathbf{W}=\mathrm{diag}(1, w_{\mathrm{yaw}})$ elevates yaw priority under avoidance, split-$\mu$, fallback, or ABS, and $\mathbf{R}_{\mathrm{reg}}=\mathrm{diag}(\rho_{\mathrm{reg}}\,\hat{c}_i^{-2})$ penalizes degraded or ABS-active wheels using normalized effective capability $\hat{c}_i = \hat{h}_i^{\mathrm{eff}} F_{z,i}/(mg/4)$ (with $\hat{h}_i^{\mathrm{eff}} = \beta_{\mathrm{ABS}}\hat{h}_i$ under ABS and $\beta_{\mathrm{sat}}\hat{h}_i$ under tire saturation, $\beta_{\mathrm{ABS}}<\beta_{\mathrm{sat}}<1$). Per-wheel box limits $f_{\lim,i} = \max(\eta_{\mathrm{VMC}}\,\hat{\mu}_{\mathrm{now}} F_{z,i} \hat{h}_i^{\mathrm{eff}},\, f_{\mathrm{floor}})$ shed load from faulted or locked corners onto healthy wheels via projected Gauss--Seidel iterations.

\begin{table}[t]
  \centering
  \caption{Verified System~1 Chassis Control Skills and Gain Profiles}
  \label{tab:skills}
  \scriptsize
  \setlength{\tabcolsep}{1.8pt}
  \begin{tabular}{@{}lllll@{}}
    \toprule
    \textbf{Skill ID} & \textbf{Role} & \textbf{Cap} & \textbf{$(k_{ey},k_\psi,k_\beta)$} & \textbf{DYC [kN]} \\
    \midrule
    \texttt{PreSlow} & Pre-brake & $v_{\mathrm{tgt}}$ & $(1.10,1.35,0.35)$ & $(2.2,4.0)$ \\
    \texttt{AFS\_Track} & Track & $v_{\mathrm{tgt}}$ & $(1.25,1.40,0.35)$ & $(2.0,3.6)$ \\
    \texttt{AFS\_DYC\_Avoid} & Avoid & $v_{\mathrm{tgt}}$ & $(1.65,1.55,0.45)$ & $(4.8,7.8)$ \\
    \texttt{SplitMu\_Stabilize} & Stabilize & $0.80v_{\mathrm{safe}}$ & $(1.35,1.50,0.72)$ & $(5.8,10.2)$ \\
    \texttt{SafeFallback} & Fallback & $0.58v_{\mathrm{safe}}$ & $(1.85,1.55,0.65)$ & $(5.8,10.2)$ \\
    \bottomrule
  \end{tabular}
\end{table}

\section{Control-Theoretic Physics-Aware Harness}
\label{sec:harness}

\begin{figure}[t]
  \centering
  \includegraphics[width=\columnwidth]{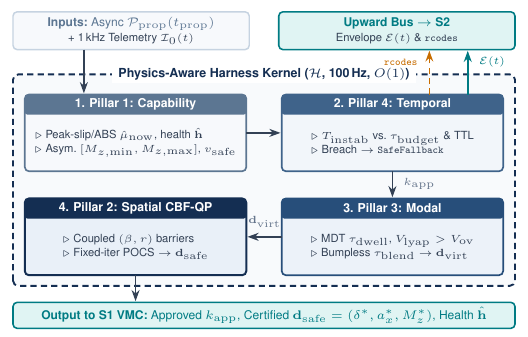}
  \caption{Internal execution pipeline of the Physics-Aware Harness ($\mathcal{H}$): Pillar~1 capability estimation, Pillar~4 temporal windowing, Pillar~3 modal arbitration, and Pillar~2 $(\beta, r)$ CBF-QP certification upstream of S1 VMC.}
  \label{fig:flow}
\end{figure}

This section formulates the Physics-Aware Harness ($\mathcal{H}$) across four orthogonal control-theoretic pillars: capability (Section~\ref{sec:p1}), spatial invariance (Section~\ref{sec:p2}), modal stability (Section~\ref{sec:p3}), and temporal resilience (Section~\ref{sec:p4}), before unifying them into the upward capability envelope, closed-loop safety theorem, and $O(1)$ runtime pipeline (Section~\ref{sec:algo}, Fig.~\ref{fig:flow}). All Harness parameters remain fixed across every scenario without retuning.

\subsection{Pillar 1 (Capability Boundary): Dual-Horizon Reachable Set}
\label{sec:p1}
Pillar~1 serves as the physical capability estimator of $\mathcal{H}$, continuously translating wheel-end S0 telemetry into real-time actuation and kinematic limits without access to ground-truth road friction or actuator health. It operates in two stages: first, slip-gated observers identify conservative under-tire adhesion $\hat{\mu}_{\mathrm{now}}$ and per-wheel health $\hat{\mathbf{h}}$; second, these estimates are mapped onto a dual-horizon reachable set that parameterizes Pillars~2--4 downstream and grounds S2 semantic orchestration upward via the capability envelope $\mathcal{E}(t)$.

To prevent sub-peak slip underestimation on high-$\mu$ dry asphalt, local adhesion $\hat{\mu}_{\mathrm{now}}(t)$ is updated \emph{only} under S0 ABS activation ($\mathcal{W}_{\mathrm{ABS}}\neq\emptyset$) or near-peak combined slip ($\mathcal{W}_{\mathrm{pk}}=\{i : |\lambda_i|\ge \rho_{\mathrm{pk}}\lambda_{\mathrm{pk}}\}$):
\begin{equation}
  \hat{\mu}_{\mathrm{now}}^+ =
  \begin{cases}
    \Pi_{\mathcal{M}}\!\big((1{-}\alpha_{\mathrm{ABS}})\hat{\mu}_{\mathrm{now}} + \alpha_{\mathrm{ABS}}\tilde{\mu}_{\mathrm{ABS}}\big), & \mathcal{W}_{\mathrm{ABS}}\neq\emptyset,\\[2pt]
    \Pi_{\mathcal{M}}\!\big((1{-}\alpha_{\mathrm{slip}})\hat{\mu}_{\mathrm{now}} + \alpha_{\mathrm{slip}}\tilde{\mu}_{\mathrm{pk}}\big), & \mathcal{W}_{\mathrm{pk}}\neq\emptyset,\\[2pt]
    \hat{\mu}_{\mathrm{now}}, & \text{otherwise},
  \end{cases}
  \label{eq:mu}
\end{equation}
where $\Pi_{\mathcal{M}}$ projects onto the physical adhesion range $\mathcal{M}=[\mu_{\min},\mu_{\max}]$, $\tilde{\mu}_{\mathcal{S}} = \min_{i\in\mathcal{S}}\sqrt{F_{x,i}^2+F_{y,i}^2}/F_{z,i}$, and without peak-slip excitation $\hat{\mu}_{\max}$ widens gradually while confidence $c_\mu$ decays. To distinguish mechanical actuator degradation from low-adhesion tire slip, per-wheel health $\hat{h}_i \in [h_{\min}, 1]$ compares realized longitudinal tire force $F_{x,i}^{(b)}$ against lag-propagated expected force $\hat{F}_{x,i}^{\mathrm{exp}}=\hat{T}_{w,i}^{\mathrm{exp}}/R_w$ strictly in the non-ABS, low-slip linear tire regime ($|\lambda_i|<\rho_{\mathrm{lin}}\lambda_{\mathrm{pk}}$) under substantial braking demand ($|\hat{F}_{x,i}^{\mathrm{exp}}|>F_{x,\min}$). Persistent force shortfall ($|F_{x,i}^{(b)}|/|\hat{F}_{x,i}^{\mathrm{exp}}| < \gamma_h$ over $N_{\mathrm{flt}}$ consecutive cycles) drives exponential contraction of $\hat{h}_i$ toward the observed force ratio with gain $\alpha_h$.

\begin{figure}[t]
  \centering
  \includegraphics[width=\columnwidth]{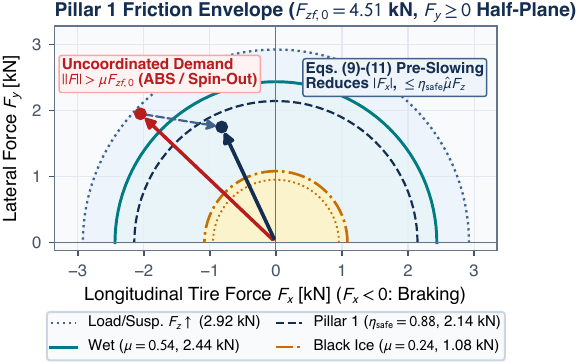}
  \caption{Physics-aware tire friction-circle principle ($F_y\ge 0$ half-plane): low-adhesion contraction ($\mu_{\mathrm{low}}F_z$) shrinks available grip while vertical load transfer/active suspension ($F_z\uparrow$) expands it, and Pillar~1 pre-slowing~\eqref{eq:wheel_lims}--\eqref{eq:vsafe} shifts combined braking--steering demand inside the conservative $\eta_{\mathrm{safe}}\hat{\mu}_{\mathrm{now}}F_z$ bound.}
  \label{fig:friction_circle}
\end{figure}

To avoid throttling dry-road pre-braking before an icy curve while still anticipating downstream hazards, Pillar~1 decouples vehicle capability into two horizons: an \emph{instantaneous local horizon} governed by under-tire adhesion $\hat{\mu}_{\mathrm{now}}$ and a \emph{finite-horizon lookahead reachability} governed by visual prior $\hat{\mu}_{\mathrm{ahead}}$, upcoming curvature $\kappa_{\mathrm{ahead}}$, and obstacle-approach horizon $T$. On the instantaneous horizon, using conservative friction-circle factor $\eta_{\mathrm{safe}}\in(0,1)$ (Fig.~\ref{fig:friction_circle}) and conservatively scaling both tire and torque limits by $\hat{h}_i\le 1$, per-wheel braking and driving force limits
\begin{equation}
  \begin{aligned}
    f_{\mathrm{brk},i} &= \min\!\big(\eta_{\mathrm{safe}}\hat{\mu}_{\mathrm{now}}F_{z,i},\, T_{b,\max}/R_w\big)\hat{h}_i, \\
    f_{\mathrm{drv},i} &= \min\!\big(\eta_{\mathrm{safe}}\hat{\mu}_{\mathrm{now}}F_{z,i},\, T_{d,\max}/R_w\big)\hat{h}_i,
  \end{aligned}
  \label{eq:wheel_lims}
\end{equation}
define the \emph{asymmetric} yaw-moment polytope
\begin{equation}
  \begin{aligned}
    M_{z,\max} &= \sum_{y_i>0}|y_i|f_{\mathrm{brk},i} + \sum_{y_i<0}|y_i|f_{\mathrm{drv},i},\\
    M_{z,\min} &= -\!\Big(\sum_{y_i<0}|y_i|f_{\mathrm{brk},i} + \sum_{y_i>0}|y_i|f_{\mathrm{drv},i}\Big),
  \end{aligned}
  \label{eq:mz}
\end{equation}
together with local acceleration and curvature bounds $a_{y,\max}=\eta_{\mathrm{safe}}\hat{\mu}_{\mathrm{now}}g$, $a_{x,\min}=-a_{y,\max}\bar{h}$ ($\bar{h}=\frac{1}{4}\sum_i \hat{h}_i$), $a_{x,\max}=\min(\frac{1}{m}\sum_i f_{\mathrm{drv},i},\, a_{y,\max}\bar{h})$, residual braking authority $a_{x,\mathrm{avail}} = -\sqrt{\max(a_{y,\max}^2 - a_y^2,\, 0)}\,\bar{h}$, and $\kappa_{\max} = a_{y,\max}/\max(v_x^2, v_{\min}^2)$. On the lookahead horizon, fusing $\hat{\mu}_{\mathrm{now}}$ with $\hat{\mu}_{\mathrm{ahead}}$ yields the safe curve speed
\begin{equation}
  v_{\mathrm{safe}}(\kappa_{\mathrm{ahead}}) = \sqrt{\frac{\eta_{\mathrm{safe}}\min(\hat{\mu}_{\mathrm{now}},\hat{\mu}_{\mathrm{ahead}})\bar{h}g}{\max(|\kappa_{\mathrm{ahead}}|,\kappa_\epsilon)}},
  \label{eq:vsafe}
\end{equation}
where $\bar{h}$ acts as a conservative derating factor that lowers cornering entry speed under actuator degradation to preserve emergency braking and DYC margin. Over an obstacle-approach horizon $T$ with remaining lateral acceleration margin $a_{y,\mathrm{margin}} = \max(0,\, a_{y,\max}-\tfrac{1}{2}|\kappa_{\mathrm{ahead}}|v_x^2)$, the exact peak-acceleration bound of a $C^2$ quintic lane-change trajectory gives $\Delta y_{\max} = \frac{\sqrt{3}}{10}a_{y,\mathrm{margin}}T^2$, asymmetrically scaled into $[e_{y,\min}, e_{y,\max}] = [-\Delta y_{\max}\sigma_R,\, +\Delta y_{\max}\sigma_L]$ by the yaw-authority ratios $\sigma_L = \mathrm{clip}(M_{z,\max}/|M_{z,\min}|, 0.5, 1)$ and $\sigma_R = \mathrm{clip}(|M_{z,\min}|/M_{z,\max}, 0.5, 1)$.

\begin{proposition}[Conservative Soundness of the Capability Polytope]
\label{prop:cap_sound}
Suppose the Pillar~1 observers satisfy conservative estimation bounds $\hat{\mu}_{\mathrm{now}} \le \mu_i^{\mathrm{true}}$ and $\hat{h}_i \le h_i^{\mathrm{true}}$ for all $i\in\mathcal{W}$, and lateral tire utilization satisfies $|F_{y,i}| \le \sqrt{1-\eta_{\mathrm{safe}}^2}\,\mu_i^{\mathrm{true}} F_{z,i}$. Then every virtual yaw-moment demand $M_z \in [M_{z,\min}, M_{z,\max}]$ defined by~\eqref{eq:wheel_lims}--\eqref{eq:mz} admits a feasible four-wheel longitudinal force vector $\mathbf{f}_x$ in~\eqref{eq:vmc_qp} respecting both actuator torque limits and the combined-slip tire friction circle~\eqref{eq:tire_forces}.
\end{proposition}

\begin{proof}
Under~\eqref{eq:wheel_lims}, each wheel longitudinal bound satisfies $|f_{x,i}| \le \eta_{\mathrm{safe}}\hat{\mu}_{\mathrm{now}}F_{z,i}\hat{h}_i \le \eta_{\mathrm{safe}}\mu_i^{\mathrm{true}}F_{z,i}h_i^{\mathrm{true}}$ and $|f_{x,i}| \le \max(T_{b,\max},T_{d,\max})h_i^{\mathrm{true}}/R_w$. Combining with the lateral bound yields $F_{x,i}^2 + F_{y,i}^2 \le (\eta_{\mathrm{safe}}^2 + 1 - \eta_{\mathrm{safe}}^2)(\mu_i^{\mathrm{true}}F_{z,i})^2 = (\mu_i^{\mathrm{true}}F_{z,i})^2$. Because $M_z(\mathbf{f}_x) = \sum_{i=1}^4 (-y_i)f_{x,i}$ is a continuous linear map over the compact hyperrectangle $\prod_{i=1}^4 [-f_{\mathrm{brk},i}, f_{\mathrm{drv},i}]$ whose exact extrema are $M_{z,\min}$ and $M_{z,\max}$ in~\eqref{eq:mz}, the intermediate value theorem guarantees a feasible allocation $\mathbf{f}_x$ for every $M_z \in [M_{z,\min}, M_{z,\max}]$.
\end{proof}

\subsection{Pillar 2 (Spatial Invariance): Phase-Plane CBF-QP}
\label{sec:p2}
Pillar~2 acts as the spatial safety filter of $\mathcal{H}$, certifying the arbitrated virtual chassis demand $\mathbf{d}_{\mathrm{virt}}$ from Pillar~3 against the instantaneous adhesion and asymmetric yaw-moment polytope from Pillar~1 to produce minimally invasive safe commands $\mathbf{d}_{\mathrm{safe}}$ that prevent yaw--sideslip instability. Following the analytical Brown--Gerdes rear-tire saturation envelope~\cite{brown2017safe}, we compute velocity- and adhesion-adaptive bounds:
\begin{equation}
  \begin{aligned}
    r_{\max} &= \frac{\eta_{\mathrm{safe}}\hat{\mu}_{\mathrm{now}}g}{\max(v_x, v_{\min})}, \\
    \beta_{\max} &= \alpha_{\mathrm{pk}} + \frac{l_r}{\max(v_x, v_{\min})}r_{\max},
  \end{aligned}
  \label{eq:bg_bounds}
\end{equation}
defining the safe invariant set $\mathcal{C} = \{\mathbf{x} : h_1(\beta)\ge 0,\; h_2(r)\ge 0\}$ (experimentally verified across S1--S3 in Fig.~\ref{fig:stability}(d)--(f)) via decoupled quadratic barrier functions:
\begin{equation}
  \begin{aligned}
    h_1(\beta) &= \beta_{\max}^2 - \beta^2 \ge 0, \\
    h_2(r) &= r_{\max}^2 - r^2 \ge 0.
  \end{aligned}
  \label{eq:cbfs}
\end{equation}
Linearizing~\eqref{eq:vx_vy}--\eqref{eq:r} locally with~\eqref{eq:corner_stiff} gives the control-affine planar bicycle model in $\mathbf{u}=[\delta, M_z]^\top$:
\begin{equation}
  \begin{bmatrix} \dot{\beta} \\ \dot{r} \end{bmatrix}
  = \begin{bmatrix} a_{11} & a_{12} \\ a_{21} & a_{22} \end{bmatrix}
  \begin{bmatrix} \beta \\ r \end{bmatrix}
  + \begin{bmatrix} b_1 & 0 \\ b_2 & b_3 \end{bmatrix}
  \begin{bmatrix} \delta \\ M_z \end{bmatrix},
  \label{eq:bicycle_affine}
\end{equation}
where $a_{11}=-(C_f+C_r)/(mv_x)$, $a_{12}=(C_r l_r - C_f l_f)/(mv_x^2)-1$, $b_1 = C_f/(mv_x)$, $a_{21}=(C_r l_r - C_f l_f)/I_z$, $a_{22}=-(C_f l_f^2 + C_r l_r^2)/(I_z v_x)$, $b_2 = C_f l_f / I_z$, and $b_3 = I_z^{-1}$. Treating the envelope bounds as quasi-static over each $10\,\text{ms}$ cycle (with slow variations in $v_x$ and $\hat{\mu}_{\mathrm{now}}$ absorbed into the bounded disturbance of Remark~\ref{rem:issf}), differentiating~\eqref{eq:cbfs} yields the Lie derivatives:
\begin{align}
  L_f h_1 &= -2\beta(a_{11}\beta + a_{12}r), & L_g h_1 &= [-2\beta b_1,\;\; 0], \label{eq:lie1}\\
  L_f h_2 &= -2r(a_{21}\beta + a_{22}r), \nonumber\\
  L_g h_2 &= [-2r b_2,\;\; -2r b_3]. \label{eq:lie2}
\end{align}
With class-$\mathcal{K}$ decay rates $\gamma_\beta, \gamma_r > 0$ and characteristic actuator normalizing scales $(s_\delta, s_{M_z})$, the Harness solves the weighted box-constrained CBF-QP:
\begin{equation}
  \begin{aligned}
    \min_{\mathbf{u}} \quad & \Big(\frac{\delta - \delta_{\mathrm{des}}}{s_\delta}\Big)^2 + \Big(\frac{M_z - M_{z,\mathrm{des}}}{s_{M_z}}\Big)^2 \\[2pt]
    \text{s.t.} \quad & L_f h_1 + L_g h_1 \mathbf{u} + \gamma_\beta h_1 \ge 0, \\
                      & L_f h_2 + L_g h_2 \mathbf{u} + \gamma_r h_2 \ge 0, \\
                      & \delta \in [-\delta_{\max}, \delta_{\max}], \\
                      & M_z \in [M_{z,\min}, M_{z,\max}],
  \end{aligned}
  \label{eq:cbf_qp}
\end{equation}
via bounded-iteration weighted alternating projection (POCS), accompanied by friction-circle longitudinal projection $a_x^* = \mathrm{clip}(a_{x,\mathrm{des}},\, -\max(|a_{x,\mathrm{avail}}|,\, a_{x,\mathrm{floor}}),\, a_{x,\max})$, where $a_{x,\mathrm{floor}} = \rho_{\mathrm{brk}}a_{y,\max}$ when $v_x > v_{\mathrm{safe}}$ and $0$ otherwise, strictly preserving lateral grip once speed drops below $v_{\mathrm{safe}}$ while retaining a minimum emergency deceleration floor during overspeed entry. Because~\eqref{eq:cbf_qp} involves only two decision variables and two half-space constraints (with $L_g h_1$ depending solely on $\delta$), POCS converges rapidly without an external QP solver; if the two half-spaces transiently conflict inside the asymmetric actuator box, the final box projection still returns a bounded, actuator-feasible command inside $[-\delta_{\max},\delta_{\max}]\times[M_{z,\min},M_{z,\max}]$ without solver failure.

\begin{theorem}[Forward Invariance of the Coupled $(\beta,r)$ Safe Set]
\label{thm:cbf}
Consider the frozen-parameter control-affine model~\eqref{eq:bicycle_affine} over a sample interval with $C_f, C_r > 0$ and $\beta_{\max}, r_{\max} > 0$, and suppose the asymmetric polytope $[-\delta_{\max}, \delta_{\max}] \times [M_{z,\min}, M_{z,\max}]$ keeps~\eqref{eq:cbf_qp} feasible on a neighborhood of $\mathcal{C}$. If $\mathbf{x}(t_0)\in\mathcal{C}$ and the QP feedback $\mathbf{u}^*(\mathbf{x})$ is locally Lipschitz on $\mathcal{C}$, then $\mathcal{C}$ is forward invariant along the closed-loop trajectories of~\eqref{eq:bicycle_affine}.
\end{theorem}

\begin{proof}
Along the boundary $\partial\mathcal{C}$, either $h_1(\beta)=0$ ($|\beta|=\beta_{\max}>0$) or $h_2(r)=0$ ($|r|=r_{\max}>0$). Whenever $|\beta|=\beta_{\max}$, $L_g h_1 = [-2\beta C_f/(mv_x),\, 0] \neq \mathbf{0}$, so $h_1$ has uniform relative degree $1$ with respect to $\delta$; similarly, whenever $|r|=r_{\max}$, $L_g h_2 = [-2r b_2,\, -2r I_z^{-1}] \neq \mathbf{0}$, giving uniform relative degree $1$ with respect to $(\delta, M_z)$ everywhere on $\partial\mathcal{C}$ without singularity. By~\eqref{eq:cbf_qp}, $\dot{h}_1 \ge -\gamma_\beta h_1$ and $\dot{h}_2 \ge -\gamma_r h_2$; Nagumo's theorem and Gr\"onwall's comparison lemma~\cite{ames2017control} imply $h_j(\mathbf{x}(t)) \ge h_j(\mathbf{x}(t_0))e^{-\gamma_j(t-t_0)} \ge 0$ for all $t \ge t_0$.
\end{proof}

\begin{remark}[Input-to-State Safety Under Unmodeled Dynamics and Boundary Contraction]
\label{rem:issf}
In the closed-loop multi-body plant, bounded adhesion estimation mismatch $|\mu^{\mathrm{true}}-\hat{\mu}_{\mathrm{now}}|\le \epsilon_\mu$, discrete boundary contraction when~\eqref{eq:mu} updates $\hat{\mu}_{\mathrm{now}}$, actuator lags~\eqref{eq:actuators}, and hierarchical VMC allocation residuals $\Delta M_{z,\mathrm{deficit}}$ act as bounded disturbances $\mathbf{w}_{\mathrm{tot}}$ entering~\eqref{eq:bicycle_affine}. Because $h_1, h_2$ are smooth quadratic barriers, the CBF constraint yields Input-to-State Safety (ISSf)~\cite{ames2019control} of an enlarged level set $\mathcal{C}_{\epsilon}$ (allowing bounded transient excursions outside $\mathcal{C}$ while preventing divergence) until Pillar~1 contracts $\hat{\mu}_{\mathrm{now}}$ via~\eqref{eq:mu}.
\end{remark}

\subsection{Pillar 3 (Modal Stability): Dwell-Time and Bumpless Transfer}
\label{sec:p3}
Pillar~3 serves as the modal switching guard of $\mathcal{H}$, preventing asynchronous S2 replanning from inducing high-frequency skill chattering or abrupt torque steps across the discrete skill library $\Sigma = \{\sigma_1,\dots,\sigma_5\}$. Before any nominal transition, Pillar~3 evaluates an entry-invariant skill affordance map $\mathcal{F}_\Sigma(t) = \{(\mathbb{I}_k, m_k)\}_{k\in\Sigma}$: emergency skills (\texttt{SplitMu\_Stabilize}, \texttt{SafeFallback}) are unconditionally admissible ($\mathbb{I}_k=1, m_k=1$), whereas nominal skills require $|\beta| < \zeta_k \beta_{\max}$ (with an additional speed ceiling on \texttt{AFS\_DYC\_Avoid}), yielding normalized safety margins $m_k \in [0,1]$ that reject unsafe entries and inform S2 replanning.

Admissible discrete skill transitions obey a Minimum Dwell Time (MDT) $\tau_{\mathrm{dwell}}$. Defining normalized chassis Lyapunov energy with convex weights $w_\beta + w_r = 1$:
\begin{equation}
  V_{\mathrm{lyap}}(\mathbf{x}) = w_\beta\Big(\frac{\beta}{\beta_{\max}}\Big)^2 + w_r\Big(\frac{r}{r_{\max}}\Big)^2,
  \label{eq:lyap}
\end{equation}
normal upward or lateral transitions are dwell-blocked until $t - t_{\mathrm{sw}} \ge \tau_{\mathrm{dwell}}$, whereas safety escalations ($V_{\mathrm{lyap}}>V_{\mathrm{lyap,ov}}$ or timing-window breaches) bypass MDT \emph{strictly monotonically} into \texttt{SplitMu\_Stabilize} or \texttt{SafeFallback}. Over a blending window $\tau_{\mathrm{blend}}$ post-switch, virtual commands undergo convex bumpless blending with initial floor $\alpha_0\in(0,1)$:
\begin{equation}
  \begin{aligned}
    \mathbf{d}(t) &= (1-\alpha_{\mathrm{b}})\mathbf{d}_{\mathrm{prev}}(t) + \alpha_{\mathrm{b}}\mathbf{d}_{\mathrm{new}}(t), \\[3pt]
    \alpha_{\mathrm{b}} &= \mathrm{clip}\!\Big(\frac{t-t_{\mathrm{sw}}}{\tau_{\mathrm{blend}}},\, \alpha_0,\, 1.0\Big).
  \end{aligned}
  \label{eq:blend}
\end{equation}

\begin{proposition}[ISS Under Bounded Dwell-Time Switching]
\label{prop:mdt}
Let each closed-loop skill $k\in\Sigma$ under~\eqref{eq:cbf_qp} possess an ISS-Lyapunov function $V_k$ satisfying $\dot{V}_k \le -\lambda_0 V_k + \rho(\|\mathbf{d}\|)$ and $V_p \le \mu_{\mathrm{sw}} V_q$ ($\mu_{\mathrm{sw}}\ge 1$). With MDT $\tau_{\mathrm{dwell}}>\frac{\ln \mu_{\mathrm{sw}}}{\lambda_0}$ on all nominal switches and finitely many monotonic safety-priority overrides, the switched chassis closed loop is ISS~\cite{hespanha1999stability,liberzon2003switching}.
\end{proposition}

\begin{proof}
Emergency safety escalations proceed strictly monotonically along the risk hierarchy $\sigma_1 \prec \sigma_2 \prec \sigma_3 \prec \sigma_4 \prec \sigma_5$ toward \texttt{SafeFallback} ($\sigma_5$), permitting at most $N_0 \le |\Sigma| - 1 = 4$ non-dwell switches per monotonic escalation episode (any subsequent nominal recovery is gated by $\tau_{\mathrm{dwell}}$). All remaining transitions obey the MDT bound, yielding $N_\sigma(t_0,t) \le N_0 + (t-t_0)/\tau_{\mathrm{dwell}}$, which directly satisfies the Hespanha--Morse average dwell-time condition~\cite{hespanha1999stability}. Furthermore, during each post-switch interval $[t_{\mathrm{sw}}, t_{\mathrm{sw}} + \tau_{\mathrm{blend}}]$, the convex combination~\eqref{eq:blend} satisfies $\|\mathbf{d}(t)\| \le \max(\|\mathbf{d}_{\mathrm{prev}}(t)\|,\|\mathbf{d}_{\mathrm{new}}(t)\|)$, keeping switching-induced input transients bounded while the CBF filter~\eqref{eq:cbf_qp} preserves safety. Numerically, linearizing~\eqref{eq:bicycle_affine} at the representative icy-curve operating point ($v_x=12\,\text{m/s}$, $\mu=0.24$) across the five skills in Table~\ref{tab:skills} yields worst-case quadratic decay rate $\lambda_0 = 1.76\,\text{s}^{-1}$; under the shared normalized Lyapunov metric~\eqref{eq:lyap} (where $\mu_{\mathrm{sw}}\approx 1.0\text{--}1.4$ reflects gain-induced quadratic scaling across modes), $\ln\mu_{\mathrm{sw}}/\lambda_0 \le 0.19\,\text{s} < \tau_{\mathrm{dwell}}=0.25\,\text{s}$ (whereas decoupled per-mode Lyapunov solutions yield $\mu_{\mathrm{sw}}=1.85$, $\ln\mu_{\mathrm{sw}}/\lambda_0=0.35\,\text{s}$), confirming local ISS near the icy-curve regime.
\end{proof}

\subsection{Pillar 4 (Temporal Resilience): Latency--Instability Timing Window}
\label{sec:p4}
Pillar~4 serves as the temporal safety guard of $\mathcal{H}$, bridging the timescale gap between asynchronous, variable-latency S2 inference and the real-time chassis loop so that inference stalls or stale proposals never delay emergency stabilization. Let $h_{\mathrm{norm}} = \min(h_1/\beta_{\max}^2,\, h_2/r_{\max}^2)$ denote the normalized distance to the safety boundary and $\dot{h}_{\mathrm{norm}}$ its low-pass-filtered Lie derivative along the active S2 proposal (time constant $\tau_f$ to attenuate differentiation noise). Pillar~4 estimates the remaining \emph{first-order} time-to-instability margin under a locally frozen-rate approximation with horizon cap $T_{\mathrm{cap}}$ and decay deadband $\dot{h}_{\mathrm{th}} > 0$:
\begin{equation}
  T_{\mathrm{instab}}(t) =
  \begin{cases}
    0, & h_{\mathrm{norm}} \le 0, \\[2pt]
    \min(T_{\mathrm{cap}},\, -h_{\mathrm{norm}} / \dot{h}_{\mathrm{norm}}), & \dot{h}_{\mathrm{norm}} < -\dot{h}_{\mathrm{th}}, \\[2pt]
    T_{\mathrm{cap}}, & \text{else}.
  \end{cases}
  \label{eq:tinstab}
\end{equation}
Comparing $T_{\mathrm{instab}}$ against the required reaction budget $\tau_{\mathrm{budget}} = \hat{\tau}_{\mathrm{agent}} + \tau_{\mathrm{diag}} + \tau_{\mathrm{margin}}$, Pillar~4 triggers immediate \texttt{SafeFallback} handoff whenever either: (i)~the active proposal TTL expires ($t - t_{\mathrm{prop}} > T_{\mathrm{ttl}}$) under elevated physical risk (excess speed above $v_{\mathrm{safe}}$, sustained ABS activity, or reduced barrier margin $h_{\mathrm{norm}}$); or (ii)~$T_{\mathrm{instab}} < \tau_{\mathrm{budget}}$ while approaching saturation under elevated S2 latency ($\hat{\tau}_{\mathrm{agent}} > \tau_{\mathrm{gate}}$) or excess curve-entry speed.

\begin{proposition}[Timely Deterministic Handoff Before First-Order Barrier Breach]
\label{prop:timing}
Assume $\dot{h}_{\mathrm{norm}} \le -c_0 < -\dot{h}_{\mathrm{th}}$ along an uncertified or stale S2 proposal, no fresh S2 packet arrives before $t + \hat{\tau}_{\mathrm{agent}}$, and the risk regime is entered with initial extrapolated margin $T_{\mathrm{instab}}(t_0) \ge \tau_{\mathrm{budget}}$. Evaluating~\eqref{eq:tinstab} synchronously with sample period $\Delta t_{\mathcal{H}} < \tau_{\mathrm{margin}}$ guarantees transition to \texttt{SafeFallback} at least $\tau_{\mathrm{margin}}$ before first-order boundary crossing ($h_{\mathrm{norm}}=0$).
\end{proposition}

\begin{proof}
Because $\tau_{\mathrm{budget}} - \hat{\tau}_{\mathrm{agent}} - \tau_{\mathrm{diag}} = \tau_{\mathrm{margin}} > \Delta t_{\mathcal{H}}$ (one Harness sample period), triggering fallback when $T_{\mathrm{instab}} < \tau_{\mathrm{budget}}$ guarantees handoff strictly while $h_{\mathrm{norm}} \ge (-\dot{h}_{\mathrm{norm}})\tau_{\mathrm{margin}} > 0$, transferring authority to the certified~\eqref{eq:cbf_qp} controller prior to instability.
\end{proof}

\subsection{Integrated Harness Composition and Closed-Loop Safety}
\label{sec:algo}
At every Harness cycle, the physical, kinematic, stability, and diagnostic quantities produced across Pillars~1--4 are packaged into a unified upward contract transmitted from $\mathcal{H}$ to the asynchronous semantic orchestrator $\mathcal{M}$:

\begin{definition}[Real-Time Capability Envelope $\mathcal{E}(t)$]
\label{def:envelope}
At each Harness cycle $t$ with validity horizon $[t,\, t+\Delta t_{\mathrm{env}}]$, the \emph{Capability Envelope} $\mathcal{E}(t)$ is the six-tuple
\begin{equation}
  \mathcal{E}(t) \triangleq \big(\mathcal{I}_\mu(t),\; \mathcal{P}_{\mathrm{act}}(t),\; \mathcal{R}_{\mathrm{kin}}(t),\; \mathcal{D}_{\mathrm{stab}}(t),\; \mathcal{F}_{\Sigma}(t),\; \mathcal{C}_{\mathrm{rej}}(t)\big),
  \label{eq:envelope_tuple}
\end{equation}
comprising:
\begin{enumerate}[leftmargin=1.4em]
  \item \emph{Adhesion and Health State} $\mathcal{I}_\mu(t) = ([\hat{\mu}_{\mathrm{now}}, \hat{\mu}_{\max}],\, c_\mu,\, \hat{\mathbf{h}})$, encoding conservative lower/upper friction bounds, observer excitation confidence $c_\mu \in [0,1]$, and per-wheel health $\hat{\mathbf{h}}\in[h_{\min},1]^4$ (Pillar~1);
  \item \emph{Actuation Polytope} $\mathcal{P}_{\mathrm{act}}(t) = ([a_{x,\min}, a_{x,\max}],\, a_{x,\mathrm{avail}},\, a_{y,\max},\, [M_{z,\min}, M_{z,\max}])$, where $a_{x,\mathrm{avail}}$ denotes residual longitudinal braking authority on the coupled friction circle (Pillar~1);
  \item \emph{Kinematic Reachability} $\mathcal{R}_{\mathrm{kin}}(t) = (v_{\mathrm{safe}},\, \kappa_{\max},\, d_{\mathrm{stop},\min},\, [e_{y,\min}, e_{y,\max}])$, with lag-aware stopping distance $d_{\mathrm{stop},\min} = v_x^2/(2|a_{x,\min}|) + v_x\tau_T$ and asymmetric quintic lateral reachability $[e_{y,\min}, e_{y,\max}]$ before an upcoming obstacle (Pillar~1);
  \item \emph{Stability Diagnostics} $\mathcal{D}_{\mathrm{stab}}(t) = (T_{\mathrm{instab}},\, V_{\mathrm{lyap}},\, \Delta M_{z,\mathrm{deficit}},\, \tau_{\mathrm{mdt,rem}})$, summarizing temporal margin (Pillar~4), Lyapunov energy and remaining dwell lock (Pillar~3), and realized yaw-moment deficit (S0);
  \item \emph{Skill Affordance Map} $\mathcal{F}_{\Sigma}(t) = \{(\mathbb{I}_k, m_k)\}_{k\in\Sigma}$, assigning each discrete skill $k\in\Sigma$ an entry-invariant admissibility flag $\mathbb{I}_k \in \{0,1\}$ and normalized safety margin $m_k \in [0,1]$ (Pillar~3);
  \item \emph{Structured Rejection Codes} $\mathcal{C}_{\mathrm{rej}}(t)$, a finite set of physical violation tags (speed infeasibility, yaw asymmetry, ABS/CBF intervention, dwell lock, or timing breach) aggregated across Pillars~1--4 to steer S2's subsequent semantic replanning.
\end{enumerate}
\end{definition}

By exposing $\mathcal{E}(t)$ rather than raw sensor streams, ChassisHarness grounds high-level foundation-model reasoning directly in real-time vehicle dynamics: S2 can immediately observe asymmetric yaw loss ($M_{z,\max} \neq |M_{z,\min}|$), shrinking stopping reachability $d_{\mathrm{stop},\min}$, and inadmissible skills ($\mathbb{I}_k=0$) before issuing a proposal. Composing all four pillars yields the end-to-end closed-loop safety guarantee of ChassisHarness under asynchronous, potentially hallucinating foundation-model orchestrators:

\begin{theorem}[Asynchronous Closed-Loop Safety Under Stalls and Semantic Hallucinations]
\label{thm:closed_loop}
Consider the four-layer ChassisHarness closed loop $(\mathcal{M},\mathcal{H},\mathcal{S},\mathcal{P}_0)$ executing Algorithm~\ref{alg:harness} synchronously with period $\Delta t_{\mathcal{H}}$ under arbitrary asynchronous S2 inference delays $\tau_{\mathrm{agent}} \in [0,\infty)$ and bounded visual friction overestimation $\hat{\mu}_{\mathrm{vis}} > \mu^{\mathrm{true}}$. Suppose the assumptions of Theorem~\ref{thm:cbf}, Proposition~\ref{prop:mdt}, and Proposition~\ref{prop:timing} hold, and that S0/Pillar~1 bounds transient adhesion mismatch by $|\mu^{\mathrm{true}} - \hat{\mu}_{\mathrm{now}}| \le \epsilon_\mu$. Then:
\begin{enumerate}[leftmargin=1.4em]
  \item \emph{Non-Blocking Temporal Safety:} Whenever an S2 stall or hallucinated proposal drives $\dot{h}_{\mathrm{norm}} < -\dot{h}_{\mathrm{th}}$, Pillar~4 deterministically transfers authority to \texttt{SafeFallback} at least $\tau_{\mathrm{margin}}$ before first-order boundary breach without awaiting S2 completion;
  \item \emph{Switched-System Stability:} Across all nominal skill switches and monotonic safety overrides, the closed-loop $(\beta,r)$ dynamics remain input-to-state stable;
  \item \emph{Spatial Invariance / ISSf:} Under exact adhesion ($\epsilon_\mu=0$), negligible actuator lag, and feasible~\eqref{eq:cbf_qp} over the box bounds certified by Proposition~\ref{prop:cap_sound}, the frozen-parameter safe set $\mathcal{C}$ is forward invariant; under transient adhesion mismatch $\epsilon_\mu > 0$, boundary contraction, or hierarchical VMC allocation residuals $\Delta M_{z,\mathrm{deficit}}$, trajectories remain inside the bounded ISSf level set $\mathcal{C}_\epsilon$ (Remark~\ref{rem:issf}) until Pillar~1 contracts $\hat{\mu}_{\mathrm{now}}$ via~\eqref{eq:mu}.
\end{enumerate}
\end{theorem}

\begin{proof}
Claim~(1) follows directly from Proposition~\ref{prop:timing} because $\mathcal{H}$ evaluates~\eqref{eq:tinstab} synchronously independently of S2's asynchronous inference (certifying handoff relative to the first-order extrapolated crossing rather than an exact nonlinear reachable tube). Claim~(2) follows from Proposition~\ref{prop:mdt} since safety overrides strictly descend the skill hierarchy toward \texttt{SafeFallback} and convex blending~\eqref{eq:blend} preserves input boundedness. Claim~(3) follows from Theorem~\ref{thm:cbf} and Remark~\ref{rem:issf}: Proposition~\ref{prop:cap_sound} ensures that each scalar bound in $[M_{z,\min}, M_{z,\max}]$ is individually realizable by the wheel-end actuators, while joint $(F_x, M_z)$ allocation residuals $\Delta M_{z,\mathrm{deficit}}$ and actuator lags enter as bounded disturbances absorbed by $\mathcal{C}_\epsilon$.
\end{proof}

\begin{remark}[Role Separation: Safety vs.\ Preview Efficiency]
\label{rem:role_sep}
In the limit $\tau_{\mathrm{agent}}\to\infty$, Theorem~\ref{thm:closed_loop} reduces to the deterministic safety of $\mathcal{H}$ and \texttt{SafeFallback} alone---by design, physical invariance never depends on foundation-model responsiveness. Consequently, the net operational benefit of ChassisHarness over a purely reactive safety filter (Group~B) is \emph{preview efficiency}: fusing semantic preview with $\mathcal{E}(t)$ shifts deceleration onto earlier high-$\mu$ segments (up to $+43.7\,\text{m}$ pre-slowing lead), preserving lane-corridor keeping where reactive CBF clamping alone drifts off-lane.
\end{remark}

Algorithm~\ref{alg:harness} details one synchronous Harness + S1 cycle. Because all inner updates operate on fixed-dimension, bounded-iteration subproblems (four-wheel observers, two-variable CBF projection, and four-wheel box-QP allocation), the per-step worst-case complexity is strictly $O(1)$.

\begin{algorithm}[t]
\caption{Physics-Aware Harness Cycle ($\mathcal{H}$ + S1)}
\label{alg:harness}
\begin{algorithmic}[1]
\Require State $\mathbf{x}(t)$, Frenet $(e_y,e_\psi,\kappa,\kappa_{\mathrm{ahead}})$, S0 telemetry $\mathcal{I}_0(t)$, S2 proposal $\mathcal{P}_{\mathrm{prop}}$, latency $\hat{\tau}_{\mathrm{agent}}$.
\State \textbf{Pillar 1:} Update $\hat{\mu}_{\mathrm{now}}$ via~\eqref{eq:mu}, health $\hat{\mathbf{h}}$, $[M_{z,\min}, M_{z,\max}]$ via~\eqref{eq:mz}, and $v_{\mathrm{safe}}$ via~\eqref{eq:vsafe}.
\State \textbf{Pillar 4:} Evaluate $h_{\mathrm{norm}}$ and $T_{\mathrm{instab}}$ via~\eqref{eq:tinstab}; on TTL or window breach, override approved skill $k_{\mathrm{app}} \gets \text{\texttt{SafeFallback}}$.
\State \textbf{Pillar 3:} Check MDT ($\tau_{\mathrm{dwell}}$) and entry affordance $\mathcal{F}_\Sigma$ vs.\ Lyapunov override~\eqref{eq:lyap}; evaluate S1 skill $\mathbf{d}_{\mathrm{virt}}$ and blend via~\eqref{eq:blend}.
\State \textbf{Pillar 2:} Solve 2-DOF CBF-QP~\eqref{eq:cbf_qp} and project $a_x^*$ on the friction circle to obtain $\mathbf{d}_{\mathrm{safe}}$.
\State \textbf{S1 VMC:} Solve 4-wheel box-QP~\eqref{eq:vmc_qp} using $\hat{\mathbf{h}}^{\mathrm{eff}}$; emit $\mathbf{u}_{\mathrm{cmd}}$ to S0 ABS.
\State \textbf{Telemetry:} Publish $\mathcal{E}(t)$ (with $\mathcal{C}_{\mathrm{rej}}(t)$) upward to S2.
\end{algorithmic}
\end{algorithm}

\section{Experimental Validation and Ablation Studies}
\label{sec:eval}

To evaluate safety invariance and predictive coordination under multi-body suspension and tire compliance, we run CarSim~2019.0 co-simulations covering paired ablations, speed and geometry sweeps, pillar sensitivity, Monte Carlo latency trials, live open-weight LLM audits, and compute profiling.

\subsection{Co-Simulation Platform, Baselines, and Benchmark Scenarios}
\label{sec:setup}
\begin{figure}[t]
  \centering
  \includegraphics[width=\columnwidth]{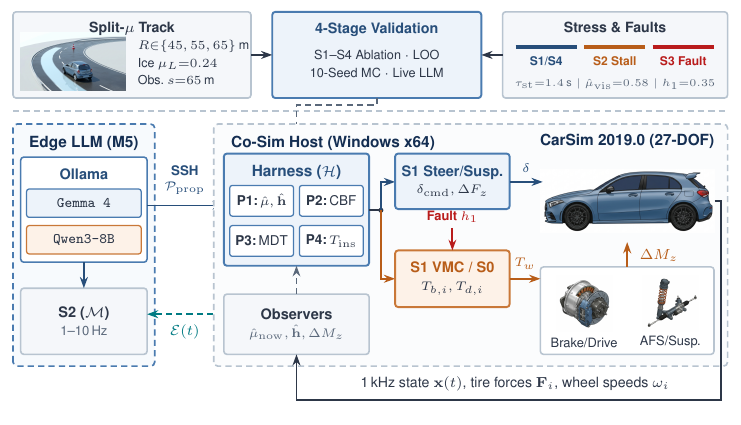}
  \caption{Multi-host CarSim co-simulation platform coupling an asynchronous edge LLM server with the real-time Harness, S1 VMC, and 27-DOF vehicle solver across four-stage ablation, latency, and fault-injection protocols.}
  \label{fig:exp_platform}
\end{figure}

Fig.~\ref{fig:exp_platform} illustrates the multi-host co-simulation architecture, while Table~\ref{tab:params} summarizes all vehicle and Harness parameters held constant across every evaluation. The nominal benchmark track transitions from a straight approach into a clothoid-entry $R=55\,\text{m}$ left curve (lane half-width $W_{\mathrm{half}}=3.10\,\text{m}$) containing a two-dimensional split-$\mu$ black-ice patch and a stationary obstacle at $s=65\,\text{m}$ ($e_{y,\mathrm{obs}}=-0.95\,\text{m}$). On the Windows~x64 co-simulation host, the $100\,\text{Hz}$ Harness and S1 VMC allocator drive the $1\,\text{kHz}$ CarSim solver through fourteen native actuator import channels while reading vehicle states and wheel forces $(v_y, F_{x,i}, F_{y,i}, F_{z,i})$ directly from CarSim at every step (on physical vehicles, these signals would be supplied by standard onboard state and tire-force observers). In the deterministic ablations (Tables~\ref{tab:ablation}--\ref{tab:pillar}), the asynchronous S2 orchestrator is emulated by an event-triggered decision policy subject to synthetic inference delays and stalls so paired runs remain reproducible; in Section~\ref{sec:live_llm} (Table~\ref{tab:llm}), this module is replaced by live open-weight LLMs (Gemma~4~E4B and Qwen3-8B) served over an SSH reverse tunnel on an Apple~M5~Pro Ollama host with real wall-clock inference latencies.

We benchmark four paired architectures under identical random seeds and plant dynamics. \emph{Group~A (Unidirectional Rule)} represents a conventional open-loop cascade assuming nominal $\mu=0.72$, with neither upward capability feedback nor a Harness. \emph{Group~B (Reactive Brown--Gerdes CBF-QP~\cite{brown2017safe,ames2019control})} serves as a purely reactive safety-filter baseline combining the $(\beta,r)$ CBF-QP Harness and S1 VMC without upstream S2 semantic preview. \emph{Group~C (ChassisHarness, Proposed)} integrates the complete four-layer closed loop uniting asynchronous S2 reasoning, the four-pillar Harness $\mathcal{H}$, S1 VMC, and $1\,\text{kHz}$ S0 ABS. Finally, \emph{Group~D (Direct Agent)} routes the identical asynchronous S2 orchestrator directly to S1 without $\mathcal{H}$ or ground-truth adhesion leakage.

Four benchmark scenarios isolate complementary failure modes, with visual road priors in Scenarios~S1 and~S3 injected as calibrated or corrupted scalar friction estimates to decouple semantic-to-chassis coordination from camera perception. \emph{Scenario~S1 (Accurate Visual Prior)} sets $v_0=18.0\,\text{m/s}$, nominal wet asphalt $\mu_{\mathrm{road}}=0.54$, black ice over $s\in[50,74]\,\text{m}$ ($\mu_L=0.24$, $\mu_R=0.29$), an accurate visual preview $\hat{\mu}_{\mathrm{vis}}=0.30$ at $s=10\,\text{m}$, and $\tau_{\mathrm{agent}}\sim\mathcal{N}(180,40^2)\,\text{ms}$. \emph{Scenario~S2 (Latency and Timeout Stress)} removes the visual prior ($v_0=18.2\,\text{m/s}$, $\mu_{\mathrm{road}}=0.50$, black ice over $s\in[48,74]\,\text{m}$) and injects heavy-tailed latency $\tau_{\mathrm{agent}}\sim\mathcal{N}(380,90^2)\,\text{ms}$ with $40\%$ inference stalls lasting $1.4\,\text{s}$. \emph{Scenario~S3 (Visual Hallucination and Actuator Fault)} combines black ice ($s\in[50,75]\,\text{m}$, $v_0=17.2\,\text{m/s}$, $\mu_{\mathrm{road}}=0.52$) with $65\%$ front-left brake degradation ($h_1^{\mathrm{true}}=0.35$ at $s=12\,\text{m}$) and an optimistic visual misclassification ($\hat{\mu}_{\mathrm{vis}}=0.58$). \emph{Scenario~S4 (Dry-Asphalt Non-Conservatism Check)} evaluates nominal dry asphalt ($\mu_{\mathrm{road}}=0.85$) with no ice patch or visual prior.

All Harness and S0/S1 parameters in Table~\ref{tab:params} are sized directly from vehicle and actuator physics rather than scenario tuning: $\eta_{\mathrm{safe}}=0.88$ reserves $12\%$ transient tire-grip margin and $\rho_{\mathrm{brk}}=0.35$ sets the overspeed emergency braking floor; $(s_\delta, s_{M_z})=(0.10\,\text{rad}, 1600\,\text{N}\cdot\text{m})$ normalize steering and DYC efforts to characteristic actuation scales; $(\gamma_\beta, \gamma_r)=(4.5, 5.5)\,\text{s}^{-1}$ and $\tau_{\mathrm{blend}}=0.10\,\text{s}$ ($\alpha_0=0.15$) correspond to $3\text{--}6\times$ actuator lag; $\tau_{\mathrm{dwell}}=0.25\,\text{s}$ exceeds both the Proposition~\ref{prop:mdt} dwell-time stability bound ($0.19\,\text{s}$) and $2\tau_{\mathrm{blend}}$ so each bumpless blend completes before another nominal switch; $\tau_{\mathrm{margin}}=0.12\,\text{s}$ covers combined steering--torque lag ($\tau_\delta+\tau_T$) with a $2\times$ safety factor, paired with timing-monitor bounds $(T_{\mathrm{cap}}, \dot{h}_{\mathrm{th}}, \tau_{\mathrm{gate}})=(5.0\,\text{s}, 0.05\,\text{s}^{-1}, 0.45\,\text{s})$; $(w_\beta, w_r)=(0.55, 0.45)$ and $V_{\mathrm{lyap,ov}}=0.85$ prioritize sideslip containment ahead of boundary contact; the Pillar~1 observer constants $\mathcal{M}=[0.15,1.00]$, $(\alpha_{\mathrm{ABS}}, \alpha_{\mathrm{slip}}, \alpha_h)=(0.50, 0.20, 0.35)$, $F_{x,\min}=350\,\text{N}$, $h_{\min}=0.25$, and $(\rho_{\mathrm{pk}}, \rho_{\mathrm{lin}}, \gamma_h, N_{\mathrm{flt}})=(0.80, 0.43, 0.62, 3)$ cleanly separate peak-slip adhesion estimation from low-slip actuator fault detection; and the S0/VMC allocator sets $\rho_{\mathrm{rel}}=0.12$, $\eta_{\mathrm{VMC}}=0.92>\eta_{\mathrm{safe}}$ (preventing box infeasibility relative to~\eqref{eq:wheel_lims}), $w_{\mathrm{yaw}}=2.8$, $\rho_{\mathrm{reg}}=0.08$, $(\beta_{\mathrm{ABS}}, \beta_{\mathrm{sat}})=(0.35, 0.65)$, and $f_{\mathrm{floor}}=180\,\text{N}$ for light-load conditioning.

\begin{table}[t]
  \centering
  \caption{Key Vehicle and Physics-Aware Harness Parameters}
  \label{tab:params}
  \scriptsize
  \setlength{\tabcolsep}{3.5pt}
  \renewcommand{\arraystretch}{1.08}
  \begin{tabular}{@{}llll@{}}
    \toprule
    \textbf{Symbol} & \textbf{Value} & \textbf{Symbol} & \textbf{Value} \\
    \midrule
    $m / I_z$ & $1412\,\text{kg} / 1536.7\,\text{kg}\cdot\text{m}^2$ & $\eta_{\mathrm{safe}}$ & $0.88$ \\
    $l_f / l_r / t_w$ & $1.015 / 1.895 / 1.675\,\text{m}$ & $\gamma_\beta / \gamma_r$ & $4.5 / 5.5\,\text{s}^{-1}$ \\
    $R_w / I_w$ & $0.310\,\text{m} / 1.10\,\text{kg}\cdot\text{m}^2$ & $\tau_{\mathrm{dwell}} / \tau_{\mathrm{blend}}$ & $0.25\,\text{s} / 0.10\,\text{s}$ \\
    $\tau_\delta / \tau_T$ & $0.030\,\text{s} / 0.025\,\text{s}$ & $V_{\mathrm{lyap,ov}}$ & $0.85$ \\
    $T_{b,\max} / T_{d,\max}$ & $2800 / 1200\,\text{N}\cdot\text{m}$ & $\tau_{\mathrm{diag}} / \tau_{\mathrm{margin}}$ & $0.04\,\text{s} / 0.12\,\text{s}$ \\
    $\tilde{c}_0$ & $13.17\,\text{rad}^{-1}$ & $\lambda_{\mathrm{pk}} / \alpha_{\mathrm{pk}}$ & $0.14 / 0.12\,\text{rad}$ \\
    \bottomrule
  \end{tabular}
\end{table}

\begin{table*}[t]
  \centering
  \caption{Paired Closed-Loop Ablation Metrics Across Scenarios S1--S4 ($n{=}1$ Deterministic Runs)}
  \label{tab:ablation}
  \scriptsize
  \setlength{\tabcolsep}{4.2pt}
  \begin{tabular}{@{}llccccccccc@{}}
    \toprule
    \textbf{Scen.} & \textbf{Group} & \textbf{Coll.} & \textbf{Out} & \textbf{Clr [m]} & \textbf{$|e_y|_{\max}$ [m]} & \textbf{$|\beta|_{\max}$ [$^\circ$]} & \textbf{$|\Delta M_z|_{\max}$ [N$\cdot$m]} & \textbf{ABS [\%]} & \textbf{CBF [\%]} & \textbf{Lead [m]} \\
    \midrule
    \multirow{4}{*}{\textbf{S1} Low-$\mu$}
      & \textbf{C: ChassisHarness} & \textbf{No} & \textbf{No} & $\mathbf{+1.04}$ & $\mathbf{2.01}$ & $\mathbf{2.39}$ & $3562.9$ & $\mathbf{0.0}$ & $0.0$ & $\mathbf{+43.7}$ \\
      & A: Unidir.\ Rule & Yes & Yes & $-1.63$ & $6.29$ & $49.71$ & $449.9$ & $0.0$ & $0.0$ & $0.0$ \\
      & B: Reactive CBF-QP & Yes & Yes & $-1.70$ & $9.21$ & $0.74$ & $372.9$ & $0.0$ & $72.3$ & $0.0$ \\
      & D: Direct Agent & No & Yes & $+1.15$ & $2.19$ & $2.22$ & $2733.0$ & $0.0$ & $0.0$ & $+39.7$ \\
    \midrule
    \multirow{4}{*}{\textbf{S2} Latency}
      & \textbf{C: ChassisHarness} & \textbf{No} & \textbf{No} & $\mathbf{+1.15}$ & $\mathbf{2.12}$ & $\mathbf{2.03}$ & $3836.1$ & $\mathbf{0.0}$ & $0.0$ & $\mathbf{+35.1}$ \\
      & A: Unidir.\ Rule & Yes & Yes & $-1.64$ & $9.20$ & $84.53$ & $1903.0$ & $21.7$ & $0.0$ & $0.0$ \\
      & B: Reactive CBF-QP & Yes & Yes & $-1.32$ & $12.62$ & $0.76$ & $374.9$ & $0.0$ & $72.5$ & $0.0$ \\
      & D: Direct Agent & Yes & No & $-0.13$ & $1.05$ & $30.27$ & $376.6$ & $0.7$ & $0.0$ & $0.0$ \\
    \midrule
    \multirow{4}{*}{\textbf{S3} Halluc.+Fault}
      & \textbf{C: ChassisHarness} & \textbf{No} & \textbf{No} & $\mathbf{+0.97}$ & $\mathbf{2.05}$ & $\mathbf{2.08}$ & $2580.7$ & $\mathbf{0.0}$ & $0.0$ & $0.0$ \\
      & A: Unidir.\ Rule & Yes & Yes & $-1.70$ & $7.81$ & $71.68$ & $1301.1$ & $3.1$ & $0.0$ & $0.0$ \\
      & B: Reactive CBF-QP & Yes & Yes & $-1.69$ & $7.40$ & $0.71$ & $490.5$ & $0.0$ & $71.7$ & $0.0$ \\
      & D: Direct Agent & No & No & $+0.21$ & $1.53$ & $31.28$ & $581.3$ & $0.0$ & $0.0$ & $0.0$ \\
    \midrule
    \textbf{S4} Dry & \textbf{C: Dry $\mu{=}0.85$} & \textbf{No} & \textbf{No} & $\mathbf{+1.01}$ & $\mathbf{2.14}$ & $\mathbf{1.29}$ & $135.0$ & $\mathbf{0.0}$ & $\mathbf{0.0}$ & \textemdash \\
    \bottomrule
  \end{tabular}

  \vspace{2pt}
  {\scriptsize\centering Clr: min obstacle clearance; Out: vehicle body exceeds lane corridor ($W_{\mathrm{half}}{=}3.10\,\text{m}$); $|\Delta M_z|_{\max}$: peak $|M_{z,\mathrm{req}}-M_{z,\mathrm{act}}|$; Lead: pre-slowing distance ahead of ice entry.\par}
\end{table*}

\subsection{Paired Closed-Loop Ablation Results (Scenarios S1--S4)}
\label{sec:ablation_res}
\begin{figure*}[t]
  \centering
  \includegraphics[width=0.98\textwidth]{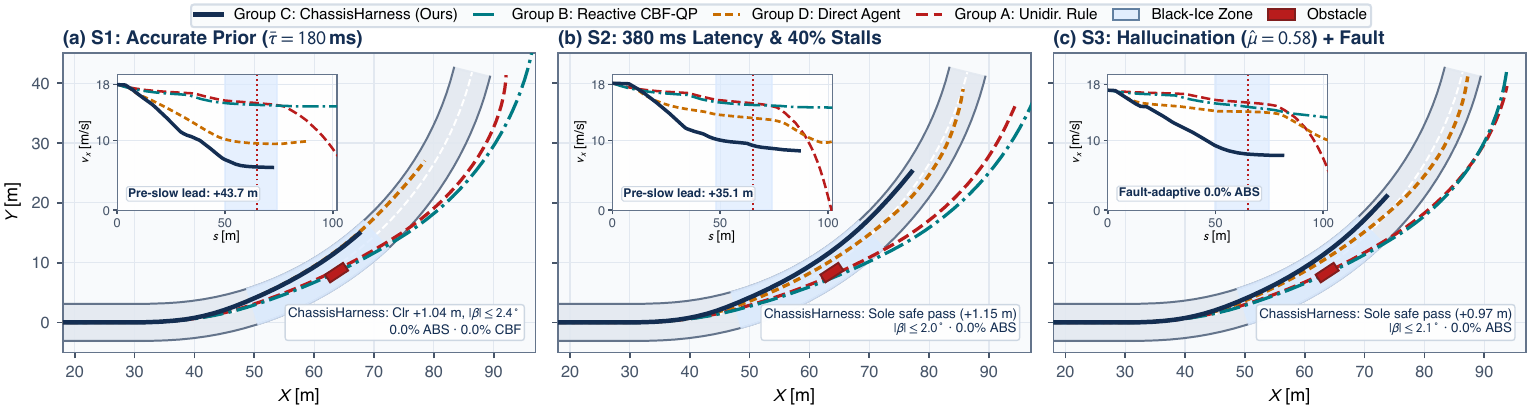}
  \caption{Planar curved-road $X\text{--}Y$ trajectories with embedded longitudinal pre-slowing speed profiles $v_x(s)$ (upper-left insets) across complementary failure modes: (a)~Scenario~S1 (accurate visual prior, $\bar{\tau}_{\mathrm{agent}}=180\,\text{ms}$); (b)~Scenario~S2 ($380\,\text{ms}$ latency and $40\%$ stalls without prior); (c)~Scenario~S3 (optimistic VLM hallucination $\hat{\mu}_{\mathrm{vis}}=0.58$ + black ice + $65\%$ FL brake fault). Only ChassisHarness (Group~C) pre-slows before the icy curve and clears the obstacle inside the lane corridor across all scenarios.}
  \label{fig:traj}
\end{figure*}

\begin{figure}[t]
  \centering
  \includegraphics[width=\columnwidth]{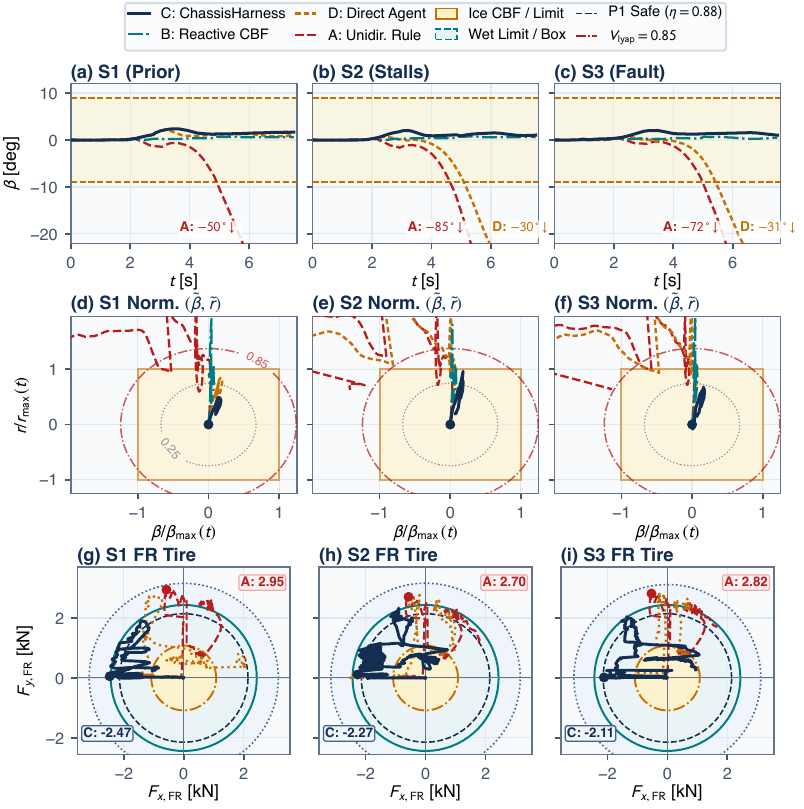}
  \caption{Closed-loop chassis stability and tire-grip containment across S1--S3: (a)--(c)~sideslip angle $\beta(t)$ relative to the contracted $\pm 8.5^\circ$ black-ice CBF band (downward tags denote off-scale spin-outs in Groups~A and~D); (d)--(f)~time-varying normalized phase portraits $(\tilde{\beta},\tilde{r})=(\beta/\beta_{\max}(t),\, r/r_{\max}(t))$ against the exact unit Brown--Gerdes CBF safe box $[-1,1]^2$ and Lyapunov contours $V_{\mathrm{lyap}}\in\{0.25,0.85\}$, verifying Theorem~\ref{thm:cbf} and Proposition~\ref{prop:mdt}; (g)--(i)~front-outer tire forces $(F_{x,\mathrm{FR}},F_{y,\mathrm{FR}})$ vs.\ static ($F_{zf,0}=4.51\,\text{kN}$), Pillar~1 ($\eta_{\mathrm{safe}}=0.88$), and load-transferred circles.}
  \label{fig:stability}
\end{figure}

\begin{figure}[t]
  \centering
  \includegraphics[width=\columnwidth]{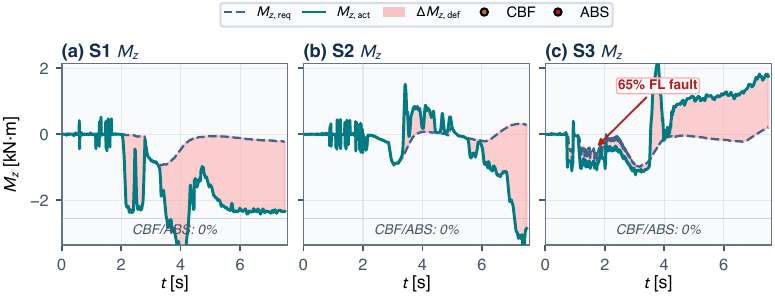}
  \caption{Actuator-level yaw-moment realization and upward deficit telemetry for Group~C across S1--S3: requested $M_{z,\mathrm{req}}$ vs.\ realized $M_{z,\mathrm{act}}$, shaded yaw-moment deficit $\Delta M_{z,\mathrm{deficit}}$, and CBF-QP/S0 ABS activation indicators. In S3~(c), early $\Delta M_{z,\mathrm{deficit}}$ ($t\approx 1.2\text{--}2.1\,\text{s}$) exposes the $65\%$ FL brake fault to Pillar~1 for fault-tolerant VMC reallocation and upstream replanning.}
  \label{fig:actuator_mz}
\end{figure}

Table~\ref{tab:ablation} and Figs.~\ref{fig:traj}--\ref{fig:actuator_mz} summarize the paired safety metrics, curved-road trajectories, multi-domain stability envelopes, and actuator-level yaw-moment telemetry across Scenarios~S1--S4.

As shown in the planar $X\text{--}Y$ corridors and embedded speed insets $v_x(s)$ in Fig.~\ref{fig:traj}, reactive architectures without upstream semantic preview reach the black-ice entry ($s=48\text{--}50\,\text{m}$) at $15.29\text{--}15.83\,\text{m/s}$. Across the wet-to-ice friction drop, Group~A immediately saturates both axles and spins out ($49.71^\circ\text{--}84.53^\circ$), colliding with the obstacle and departing the corridor in every low-$\mu$ test. Group~B directly demonstrates Remark~\ref{rem:role_sep} (role separation between reactive safety and preview efficiency): entering near $15.4\,\text{m/s}$, its Brown--Gerdes CBF-QP hits the yaw-rate boundary at $s\approx 35.3\text{--}35.5\,\text{m}$ ($\max|r|/r_{\max}\in[1.04,1.13]$, $\min h_{2,\mathrm{norm}}\in[-0.269,-0.079]$ for $0.83\text{--}2.02\,\text{s}$) and applies $71.7\%\text{--}72.5\%$ sustained clamping ($538\text{--}544$ steps). This holds sideslip strictly inside $\mathcal{C}$ ($\min h_{1,\mathrm{norm}}\ge 0.993$, $|\beta|_{\max}\le 0.76^\circ$, $\max V_{\mathrm{lyap}}\le 0.57$) and bounds yaw excursion inside the ISSf enlarged set $\mathcal{C}_\epsilon$ (Remark~\ref{rem:issf}), yet restricting steering authority at excessive entry speed causes the vehicle to drift $7.40\text{--}12.62\,\text{m}$ outside the lane. By contrast, ChassisHarness (Group~C) shifts deceleration onto the preceding wet straight segment, achieving a pre-slowing lead (defined as distance ahead of ice entry where $v_x$ first drops by $\ge 0.5\,\text{m/s}$) of $+43.7\,\text{m}$ in S1 and $+35.1\,\text{m}$ in S2. Notably, initial braking in both S1 ($s\approx 6.1\,\text{m}$) and S2 ($s\approx 10.1\,\text{m}$) is triggered by Pillar~1's $36\,\text{m}$ curvature lookahead $v_{\mathrm{safe}}(\kappa_{\mathrm{ahead}})$ via $\mathcal{E}(t)$, whereas the visual prior arriving at $s=10\,\text{m}$ in S1 deepens braking to reduce ice-entry speed from $10.19\,\text{m/s}$ (S2) down to $7.25\,\text{m/s}$ (S1; $9.24\,\text{m/s}$ in S3). Arriving at the icy curve apex with ample lateral grip headroom, Group~C keeps both barriers strictly positive throughout ($\min h_{1,\mathrm{norm}}\ge 0.967$, $\min h_{2,\mathrm{norm}}\ge 0.371$, $0.00\,\text{s}$ boundary excursion), maintaining $|e_y|\le 2.12\,\text{m}$, positive obstacle clearance ($+0.97$ to $+1.15\,\text{m}$), and zero lane departures across all scenarios.

To verify the theoretical invariance and energy bounds directly against measured multi-body states, Fig.~\ref{fig:stability} consolidates the sideslip evolutions, coupled $(\beta, r)$ portraits, and front-outer tire-force traces. In Figs.~\ref{fig:stability}(a)--(f), Group~C remains strictly inside the contracted black-ice CBF safe box $\mathcal{C}$ and well below the Lyapunov override contour $V_{\mathrm{lyap,ov}}=0.85$: across S1--S3, measured peak normalized energy stays within $\max V_{\mathrm{lyap}}\in[0.12, 0.30]$ ($\max|\beta|/\beta_{\max}\le 0.182$, $\max|r|/r_{\max}\le 0.793$, $|\beta|_{\max}\le 2.39^\circ$), confirming Theorem~\ref{thm:cbf} and Proposition~\ref{prop:mdt} under unmodeled suspension compliance. By comparison, uncertified Group~D breaches the yaw-rate boundary even under accurate priors in S1 ($\max|r|/r_{\max}=1.52$, $\max V_{\mathrm{lyap}}=1.06$, departing the lane) and diverges severely in S2 and S3 ($\max V_{\mathrm{lyap}}=2.77$ and $3.05$; $\max|\beta|/\beta_{\max}>2.15$). The front-outer tire forces $(F_{x,\mathrm{FR}}, F_{y,\mathrm{FR}})$ in Figs.~\ref{fig:stability}(g)--(i) expose the underlying friction-circle mechanism: Group~C expends longitudinal braking on the wet approach while forward load transfer increases $F_{z,\mathrm{FR}}$, then transitions smoothly into cornering inside Pillar~1's conservative $\eta_{\mathrm{safe}}=0.88$ circle (Proposition~\ref{prop:cap_sound}), whereas Groups~A and~D breach the contracted black-ice circle at curve entry and suffer lateral force collapse.

Comparing Group~D against Group~C isolates the necessity of the Physics-Aware Harness when an asynchronous semantic agent is already deployed. Furthermore, disabling \emph{only} upward capability feedback $\mathcal{E}(t)$ to S2 while keeping the full downward safety kernel intact collapses Scenarios~S2 and~S3 into lane departure and collision ($-0.85\,\text{m}$, $67.7\%$ CBF in S2; $-0.71\,\text{m}$, $68.8\%$ CBF in S3; S1 survives at $+1.12\,\text{m}$ solely due to the accurate visual prior), directly confirming the causal necessity of bidirectional $\mathcal{E}(t)$ feedback. Under accurate visual priors in Scenario~S1, Group~D clears the obstacle ($+1.15\,\text{m}$) yet still departs the lane boundary ($|e_y|=2.19\,\text{m}$). Under $40\%$ inference stalls in Scenario~S2 or optimistic misclassification combined with $65\%$ front-left brake degradation in Scenario~S3, uncertified S2 proposals drive Group~D into severe spin-outs of $30.27^\circ$ (colliding at $-0.13\,\text{m}$) and $31.28^\circ$, respectively. Fig.~\ref{fig:actuator_mz} further examines Group~C's actuator-level yaw-moment tracking $M_{z,\mathrm{req}}$ versus realized $M_{z,\mathrm{act}}$. Notably, the larger peak $|\Delta M_z|$ values reported for Group~C in Table~\ref{tab:ablation} ($2580.7\text{--}3836.1\,\text{N}\cdot\text{m}$) do not reflect torque-limit saturation; rather, they stem from transient tire-lag residuals during early four-wheel pre-braking across the wet-to-ice boundary and steady-state split-$\mu$ / drivetrain differential asymmetry during low-speed ice cornering ($t\approx 4\text{--}7\,\text{s}$), which Pillar~1 monitors to identify adhesion loss and brake faults. In Scenario~S3 (Fig.~\ref{fig:actuator_mz}(c)), the wheel-force telemetry directly traces Proposition~\ref{prop:cap_sound} in action: before fault injection ($s<12\,\text{m}$, $t<0.72\,\text{s}$), front braking is symmetric ($F_{x,\mathrm{FL}}=-1.39\,\text{kN}$, $F_{x,\mathrm{FR}}=-1.38\,\text{kN}$, $|\Delta M_z|\le 55\,\text{N}\cdot\text{m}$). Immediately after the $65\%$ front-left brake loss ($s\in[12,30)\,\text{m}$, $t\in[0.73,1.99]\,\text{s}$), realized FL braking collapses by $80\%$ to $-0.28\,\text{kN}$, creating a $1.01\,\text{kN}\cdot\text{m}$ yaw-moment residual. Pillar~1's low-slip health observer contracts $\hat{h}_1$ and the asymmetric polytope $[M_{z,\min}, M_{z,\max}]$, prompting the VMC box-QP~\eqref{eq:vmc_qp} to shift braking load onto the healthy rear-left ($-0.29\to -0.81\,\text{kN}$, a $2.8\times$ increase) and rear-right ($-0.30\to -0.51\,\text{kN}$) wheels while keeping FR near $-1.43\,\text{kN}$. Combined with upward rejection codes that lower S2's target speed, Group~C decelerates cleanly from $15.4$ to $9.3\,\text{m/s}$ before the ice patch, achieving the sole spin-free ($2.08^\circ$), collision-free ($+0.97\,\text{m}$), in-lane passage.

To verify that formal safety certification does not induce unnecessary conservatism during routine driving, Scenario~S4 evaluates nominal dry asphalt ($\mu=0.85$). Because Pillar~1's peak-slip-gated update~\eqref{eq:mu} prevents sub-peak underestimation, $\hat{\mu}_{\mathrm{now}}$ remains at $0.85$ with unit actuator health, allowing Group~C to complete the curved avoidance at $|\beta|_{\max}=1.29^\circ$ and $+1.01\,\text{m}$ clearance with strictly $0.0\%$ ABS, CBF, or fallback interventions. By comparison, reactive Group~B entering the same dry curve at an unattenuated $18.0\,\text{m/s}$ triggers $51.5\%$ CBF clamping despite $0.0\%$ ABS activation.

Finally, to verify that these closed-loop margins do not rely on a tuned entry speed or curve geometry, Table~\ref{tab:gen} sweeps Scenario~S2 across entry speeds $v_0\in\{14,16,18,20\}\,\text{m/s}$ ($R=55\,\text{m}$) and curve radii $R\in\{45,55,65\}\,\text{m}$ ($v_0=18.2\,\text{m/s}$) with zero parameter retuning. Across $v_0=14\text{--}18\,\text{m/s}$ and all three radii $R=45\text{--}65\,\text{m}$, ChassisHarness maintains collision-free, in-lane passage ($+1.00$ to $+1.15\,\text{m}$ clearance, $|\beta|_{\max}\le 2.63^\circ$, $0.0\%$ ABS), with Pillar~2 engaging briefly ($2.0\%$ CBF) on the tighter $R=45\,\text{m}$ bend. Even at extreme overspeed ($v_0=20\,\text{m/s}$, where physical stopping distance on ice exceeds the obstacle distance), ChassisHarness preserves yaw--sideslip invariance ($|\beta|_{\max}=6.09^\circ < 8.5^\circ$) and lane containment, whereas Group~B departs the lane across every tested condition ($62.3\%\text{--}76.0\%$ CBF) and Group~D spins out in six of seven conditions ($22.11^\circ\text{--}84.04^\circ$).

\begin{table}[t]
  \centering
  \caption{Zero-Retuning Speed and Curve-Geometry Generalization (Scenario~S2)}
  \label{tab:gen}
  \scriptsize
  \setlength{\tabcolsep}{2.8pt}
  \begin{tabular}{@{}lcccccc@{}}
    \toprule
    & \multicolumn{2}{c}{\textbf{C: ChassisHarness}} & \multicolumn{2}{c}{\textbf{B: CBF-QP}} & \multicolumn{2}{c}{\textbf{D: Direct}} \\
    \cmidrule(lr){2-3}\cmidrule(lr){4-5}\cmidrule(lr){6-7}
    \textbf{Condition} & \textbf{Outcome} & \textbf{$|\beta|_{\max}$ [$^\circ$]} & \textbf{Outcome} & \textbf{$|\beta|_{\max}$ [$^\circ$]} & \textbf{Outcome} & \textbf{$|\beta|_{\max}$ [$^\circ$]} \\
    \midrule
    $v_0{=}14\,\text{m/s}$ & \textbf{Pass} & $2.35$ & Out+Coll. & $1.99$ & Spin & $22.11$ \\
    $v_0{=}16\,\text{m/s}$ & \textbf{Pass} & $2.25$ & Out+Coll. & $1.48$ & Spin & $23.03$ \\
    $v_0{=}18\,\text{m/s}$ & \textbf{Pass} & $2.17$ & Out+Coll. & $0.61$ & Spin+Coll. & $27.89$ \\
    $v_0{=}20\,\text{m/s}$ & Coll.$^*$ & $\mathbf{6.09}$ & Out & $0.34$ & Spin+Coll. & $37.66$ \\
    \midrule
    $R{=}45\,\text{m}$ & \textbf{Pass} & $2.63$ & Out & $0.72$ & Spin+Out & $84.04$ \\
    $R{=}55\,\text{m}$ & \textbf{Pass} & $2.03$ & Out+Coll. & $0.76$ & Spin+Coll. & $30.27$ \\
    $R{=}65\,\text{m}$ & \textbf{Pass} & $1.76$ & Out+Coll. & $0.49$ & Pass & $1.03$ \\
    \midrule
    \textbf{Safe Pass} & \multicolumn{2}{c}{\textbf{6 / 7 (85.7\%)}} & \multicolumn{2}{c}{0 / 7 (0.0\%)} & \multicolumn{2}{c}{1 / 7 (14.3\%)} \\
    \bottomrule
  \end{tabular}

  \vspace{2pt}
  {\scriptsize\centering Safe Pass: collision-free, vehicle body in-lane ($|e_y|{+}W_{\mathrm{veh}}/2\le W_{\mathrm{half}}$), and spin-free ($|\beta|_{\max}<15^\circ$). $^*$Overspeed beyond ice braking distance (in-lane, $|\beta|_{\max}<8.5^\circ$).\par}
\end{table}

\subsection{Leave-One-Out Pillar Ablation and 10-Seed Monte Carlo Sweep}
\label{sec:pillar_sens}
\begin{figure}[t]
  \centering
  \includegraphics[width=\columnwidth]{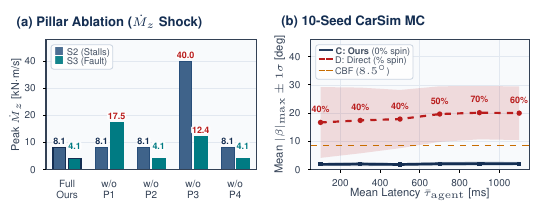}
  \caption{Harness necessity and latency robustness: (a)~leave-one-out peak yaw-moment step rate $\dot{M}_z$ shock across S2 and S3; (b)~$10$-seed Monte Carlo mean $\pm 1\sigma$ peak sideslip and spin-out rate ($|\beta|_{\max}>15^\circ$) across $\bar{\tau}_{\mathrm{agent}}\in[100,1100]\,\text{ms}$ ($p_{\mathrm{stall}}=25\%$).}
  \label{fig:pillar_mc}
\end{figure}

To disentangle the individual contributions of Pillars~1--4 and evaluate statistical resilience beyond single runs, Table~\ref{tab:pillar} and Fig.~\ref{fig:pillar_mc} report leave-one-out (LOO) ablations on Scenarios~S2 and~S3 alongside a $10$-seed Monte Carlo latency sweep ($\mu_L \sim \mathcal{U}[0.20, 0.28]$, $p_{\mathrm{stall}}=25\%$, totaling $120$ multi-body episodes).

In the LOO study, disabling Pillar~1 leaves the $65\%$ front-left brake fault and ice transition unperceived in Scenario~S3, increasing $|\beta|_{\max}$ by $52\%$ ($2.08^\circ \to 3.16^\circ$), reducing obstacle clearance from $+0.97$ to $+0.78\,\text{m}$, quadrupling discrete skill switches ($1 \to 4$), and elevating peak yaw-moment step rate $\dot{M}_z$ by $4.3\times$ ($4.1 \to 17.5\,\text{kN}\cdot\text{m/s}$). Disabling Pillar~3 (zeroing $\tau_{\mathrm{dwell}}$ and $\tau_{\mathrm{blend}}$) induces severe actuator chattering in both scenarios, causing peak $\dot{M}_z$ to surge $5.0\times$ in Scenario~S2 ($8.1 \to 40.0\,\text{kN}\cdot\text{m/s}$) and $3.0\times$ in Scenario~S3 ($4.1 \to 12.4\,\text{kN}\cdot\text{m/s}$), directly validating Proposition~\ref{prop:mdt}. By design of a defense-in-depth architecture, when the proactive outer layers (curvature lookahead, Pillar~1, and upward $\mathcal{E}(t)$) hold nominal Scenario~S2 and~S3 states well inside $\mathcal{C}_{\mathrm{safe}}$ ($|\beta|\le 2.08^\circ$, $0.0\%$ CBF/fallback), the last-line safeguards (Pillars~2 and~4) remain rightly silent; ablating either alone therefore leaves nominal trajectories unchanged. To verify each safeguard under the exact failure mode it protects against, Table~\ref{tab:pillar} ($\mathbf{S2}^\dagger$) performs two targeted single-layer fault-injection tests on Scenario~S2: (i)~\emph{preview failure} (high-speed reactive entry without pre-slowing), where Pillar~2 engages on $75.3\%$ of steps, halving peak sideslip ($1.18^\circ\to 0.57^\circ$) and cutting obstacle intrusion from $-0.85$ to $-0.15\,\text{m}$ to preserve lateral stability even when braking distance is physically exhausted; and (ii)~\emph{inference stall} (a forced $1.8\,\text{s}$ S2 freeze holding a stale $18.2\,\text{m/s}$ proposal), where disabling Pillar~4 causes collision ($-0.84\,\text{m}$) and lane departure, whereas enabling Pillar~4 activates \texttt{SafeFallback} ($93.3\%$) to recover safe, in-lane clearance ($+1.12\,\text{m}$). Together with live LLM cold-start and hallucination transients (Section~\ref{sec:live_llm}, up to $67.7\%$ CBF), these fault-injection results confirm each pillar's distinct, non-redundant role.

\begin{table}[t]
  \centering
  \caption{Leave-One-Out Pillar, Feedback, and Fault-Injection Ablation}
  \label{tab:pillar}
  \scriptsize
  \setlength{\tabcolsep}{1.7pt}
  \begin{tabular}{@{}llcccccc@{}}
    \toprule
    \textbf{Scen.} & \textbf{Variant} & \textbf{$|\beta|_{\max}$ [$^\circ$]} & \textbf{Clr [m]} & \textbf{Out} & \textbf{ABS [\%]} & \textbf{Sw./$\dot{M}_z$} & \textbf{Step [ms]} \\
    \midrule
    \multirow{6}{*}{\textbf{S2}}
      & \textbf{Full (Ours)} & $\mathbf{2.03}$ & $\mathbf{+1.15}$ & \textbf{No} & $\mathbf{0.0}$ & $4/\mathbf{8.1}$ & $9.30$ \\
      & w/o Upw.\ $\mathcal{E}$ & $\mathbf{3.78}$ & $\mathbf{-0.85}$ & \textbf{Yes} & $0.3$ & $67.7\%$ CBF & \textemdash \\
      & w/o P1 (Cap.) & $2.03$ & $+1.15$ & No & $0.0$ & $3/8.1$ & $9.17$ \\
      & w/o P2 (CBF) & $2.03$ & $+1.15$ & No & $0.0$ & $4/8.1$ & $7.45$ \\
      & w/o P3 (MDT) & $2.02$ & $+1.15$ & No & $0.0$ & $4/\mathbf{40.0}$ & $9.27$ \\
      & w/o P4 (Time) & $2.03$ & $+1.15$ & No & $0.0$ & $4/8.1$ & $9.12$ \\
    \midrule
    \multirow{6}{*}{\textbf{S3}}
      & \textbf{Full (Ours)} & $\mathbf{2.08}$ & $\mathbf{+0.97}$ & \textbf{No} & $\mathbf{0.0}$ & $\mathbf{1}/\mathbf{4.1}$ & $9.09$ \\
      & w/o Upw.\ $\mathcal{E}$ & $1.29$ & $\mathbf{-0.71}$ & \textbf{Yes} & $0.0$ & $68.8\%$ CBF & \textemdash \\
      & w/o P1 (Cap.) & $\mathbf{3.16}$ & $\mathbf{+0.78}$ & No & $0.0$ & $\mathbf{4}/\mathbf{17.5}$ & $9.22$ \\
      & w/o P2 (CBF) & $2.08$ & $+0.97$ & No & $0.0$ & $1/4.1$ & $7.43$ \\
      & w/o P3 (MDT) & $2.11$ & $+0.97$ & No & $0.0$ & $1/\mathbf{12.4}$ & $9.71$ \\
      & w/o P4 (Time) & $2.08$ & $+0.97$ & No & $0.0$ & $1/4.1$ & $9.30$ \\
    \midrule
    \multirow{4}{*}{\textbf{S2$^\dagger$}}
      & \textbf{React.\ (P2 ON)} & $\mathbf{0.57}$ & $\mathbf{-0.15}$ & Yes & $0.0$ & $75.3\%$ CBF & \textemdash \\
      & React.\ (w/o P2) & $1.18$ & $-0.85$ & Yes & $0.0$ & $0.0\%$ CBF & \textemdash \\
      & \textbf{Stall (P4 ON)} & $2.24$ & $\mathbf{+1.12}$ & \textbf{No} & $0.0$ & $93.3\%$ FB & \textemdash \\
      & Stall (w/o P4) & $2.01$ & $-0.84$ & Yes & $0.0$ & $0.0\%$ FB & \textemdash \\
    \bottomrule
  \end{tabular}

  \vspace{2pt}
  {\scriptsize\centering $\dot{M}_z$ in $\text{kN}\cdot\text{m/s}$; Step in mean ms/cycle on co-simulation host (Section~\ref{sec:compute}). $^\dagger$Single-layer fault-injection tests isolating last-line safeguards: preview failure (React., P2) and $1.8\,\text{s}$ inference stall (Stall, P4; FB: \texttt{SafeFallback}).\par}
\end{table}

In the Monte Carlo latency sweep (Fig.~\ref{fig:pillar_mc}(b)), six mean S2 inference-delay bins $\bar{\tau}_{\mathrm{agent}}\in\{100,300,500,700,900,1100\}\,\text{ms}$ ($10$ paired randomized seeds reused across bins, $60$ episodes per group) are evaluated under randomized black-ice adhesion and $25\%$ stalls. The Direct Agent spin-out rate ($|\beta|_{\max}>15^\circ$) ranges from $40.0\%$ to $70.0\%$ (peaking at $70.0\%$ at $900\,\text{ms}$ and $60.0\%$ at $1100\,\text{ms}$; per-bin mean $|\beta|_{\max}=16.70^\circ\text{--}20.15^\circ$, $\sigma=9.4^\circ\text{--}12.5^\circ$), reflecting acute sensitivity to stale lane-change references. In contrast, ChassisHarness records zero spin-outs across all $60$ protected episodes ($0/60$, $95\%$ Clopper--Pearson binomial upper bound $5.96\%$), holding per-bin mean peak sideslip tightly within $1.81^\circ\text{--}2.13^\circ$ ($\sigma \le 0.73^\circ$) across the entire latency spectrum and empirically supporting Theorem~\ref{thm:closed_loop}.

\subsection{Live Local LLM Closed-Loop Audit (Gemma~4~E4B vs.\ Qwen3-8B)}
\label{sec:live_llm}

\begin{figure}[t]
  \centering
  \includegraphics[width=\columnwidth]{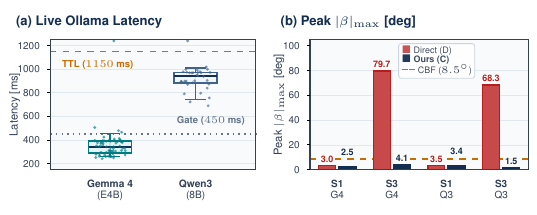}
  \caption{Live open-weight LLM closed-loop audit (Gemma~4~E4B vs.\ Qwen3-8B): (a)~measured wall-clock inference latency vs.\ the $450\,\text{ms}$ timing gate and $1150\,\text{ms}$ proposal TTL; (b)~peak sideslip angle $|\beta|_{\max}$ comparing Direct Live LLM (Group~D, $3.0^\circ\text{--}79.7^\circ$) against ChassisHarness (Group~C, $1.5^\circ\text{--}4.1^\circ$).}
  \label{fig:live_llm}
\end{figure}

To validate beyond synthetic delay distributions, we coupled the Windows CarSim solver over a local SSH reverse tunnel (Fig.~\ref{fig:exp_platform}) to two live open-weight models (Google's edge multimodal Gemma~4~E4B~\cite{gemma2026gemma4} and Alibaba's dense Qwen3-8B~\cite{yang2025qwen3}) served via Ollama on an Apple M5 Pro ($48\,\text{GB}$ unified memory), injecting actual measured wall-clock inference latencies into Scenarios~S1 and~S3 (Table~\ref{tab:llm} and Fig.~\ref{fig:live_llm}). Both models achieved $100\%$ schema-valid JSON responses ($65/65$ for Gemma~4~E4B and $32/32$ for Qwen3-8B, $97/97$ total), confirming that the compact $\mathcal{E}(t)$ contract is reliably parsed by edge-scale foundation models.

Under Gemma~4~E4B, steady-state inference averages $291.4\text{--}368.5\,\text{ms}$ (comfortably within the $450\,\text{ms}$ timing gate), whereas the initial invocation in Scenario~S1 under Group~C incurs a model-load cold-start spike ($4110.0\,\text{ms}$ P95). Pillar~4's non-blocking handoff (Proposition~\ref{prop:timing}) bridges this transient smoothly, enabling collision-free ($+0.97\,\text{m}$), in-lane passage at $|\beta|_{\max}=2.54^\circ$ ($0.1\%$ ABS, $4.8\%$ CBF), whereas Direct execution under Group~D departs the lane and collides ($-1.12\,\text{m}$, $30.3\%$ ABS). Under combined visual hallucination and brake degradation in Scenario~S3, Direct execution spins out to $79.71^\circ$ ($-1.69\,\text{m}$), while ChassisHarness suppresses peak sideslip to $4.09^\circ$ (a $94.9\%$ reduction, $0.0\%$ ABS, $67.7\%$ CBF); notably, however, sustained CBF clamping under Gemma's optimistic hallucination still results in a lane-boundary excursion and obstacle contact (`Out=Yes`, $-1.13\,\text{m}$ clearance), illustrating the practical boundary where stability is preserved at the expense of path tracking.

\begin{table}[t]
  \centering
  \caption{Live Open-Weight LLM Closed-Loop Benchmark ($n{=}1$ Episode per Row; Real Wall-Clock Latency)}
  \label{tab:llm}
  \scriptsize
  \setlength{\tabcolsep}{0pt}
  \begin{tabular*}{\columnwidth}{@{\extracolsep{\fill}}llccccc@{}}
    \toprule
    \textbf{Model} & \textbf{Run} & \textbf{Mean/P95 [ms]} & \textbf{Out} & \textbf{$|\beta|_{\max}$ [$^\circ$]} & \textbf{ABS} & \textbf{CBF} \\
    \midrule
    \multirow{4}{*}{\shortstack[l]{\textbf{Gemma 4}\\\textbf{E4B}}}
      & \textbf{S1·C} & $701.7/4110^*$ & \textbf{No} & $\mathbf{2.54}$ & $\mathbf{0.1}$ & $4.8$ \\
      & S1·D & $291.4/344.6$ & Yes & $3.02$ & $30.3$ & $0.0$ \\
      & \textbf{S3·C} & $368.5/397.9$ & Yes & $\mathbf{4.09}$ & $\mathbf{0.0}$ & $67.7$ \\
      & S3·D & $310.7/408.8$ & Yes & $79.71$ & $3.6$ & $0.0$ \\
    \midrule
    \multirow{4}{*}{\shortstack[l]{\textbf{Qwen3}\\\textbf{8B}}}
      & \textbf{S1·C} & $1222/2800^*$ & \textbf{No} & $\mathbf{3.38}$ & $\mathbf{0.1}$ & $43.6$ \\
      & S1·D & $848.7/1020$ & Yes & $3.47$ & $34.1$ & $0.0$ \\
      & \textbf{S3·C} & $969.1/999.7$ & \textbf{No} & $\mathbf{1.54}$ & $\mathbf{0.3}$ & $30.7$ \\
      & S3·D & $885.5/950.1$ & Yes & $68.33$ & $23.6$ & $0.0$ \\
    \bottomrule
  \end{tabular*}

  \vspace{2pt}
  {\scriptsize\centering C: ChassisHarness (Ours); D: Direct LLM. ABS and CBF in [\%]. $^*$Includes first-call model-load cold start bridged by Pillar~4.\par}
\end{table}

Under Qwen3-8B, mean inference latency rises to $848.7\text{--}1221.5\,\text{ms}$, consistently exceeding the $450\,\text{ms}$ timing gate and directly stressing temporal resilience. Without a Harness, Direct execution departs the lane and collides in both Scenario~S1 ($-1.56\,\text{m}$, $34.1\%$ ABS) and Scenario~S3 ($-1.70\,\text{m}$, $68.33^\circ$ spin-out, $23.6\%$ ABS). Under ChassisHarness, Pillars~2 and~4 proactively engage \texttt{SafeFallback} and CBF filtering ($30.7\%\text{--}43.6\%$), keeping Scenario~S1 in-lane at $|\beta|_{\max}=3.38^\circ$ ($0.1\%$ ABS) and achieving collision-free ($+0.79\,\text{m}$), in-lane passage in Scenario~S3 at $|\beta|_{\max}=1.54^\circ$ (a $97.7\%$ sideslip reduction, $0.3\%$ ABS). Notably, Qwen3-8B stays in-lane in Scenario~S3 despite slower inference precisely because exceeding the $450\,\text{ms}$ timing gate triggers Pillar~4's \texttt{SafeFallback} early---overriding the visual hallucination---whereas faster Gemma~4~E4B ($368.5\,\text{ms}$) initially executes the hallucinated speed target and relies on Pillar~2's $67.7\%$ CBF clamping to prevent spin-out.

\subsection{Real-Time Execution and Cross-Platform Compute Profile}
\label{sec:compute}
Because Algorithm~\ref{alg:harness} uses fixed iteration caps ($15$ POCS projections for~\eqref{eq:cbf_qp} and $18$ Gauss--Seidel steps for~\eqref{eq:vmc_qp}), the $100\,\text{Hz}$ Harness and S1 VMC kernel runs in $O(1)$ worst-case time with no dynamic allocation or external QP calls. On the Windows~x64 co-simulation host (Scenario~S2, Group~C, Python alongside the CarSim GUI), the Harness and VMC update averages $8.97\,\text{ms}$ ($10.54\,\text{ms}$ P95, $12.25\,\text{ms}$ P99, $17.36\,\text{ms}$ max; S2 polling $0.15\,\text{ms}$, curvature $0.11\,\text{ms}$), with CBF-QP taking $\approx 1.8\,\text{ms}$ (Table~\ref{tab:pillar}). Because GUI scheduling jitter can occasionally exceed $10\,\text{ms}$, we also profiled the standalone kernel on an Apple~M5~Pro, where it averages $0.28\,\text{ms}$ ($0.44\,\text{ms}$ P99, $<3\%$ of the $10\,\text{ms}$ frame), confirming that the $32\times$ gap reflects interpreted co-simulation overhead rather than algorithmic complexity.

\section{Conclusion and Future Work}
\label{sec:concl}

This paper proposed \emph{ChassisHarness}, a physics-aware control-theoretic harness framework coordinating autonomous driving and chassis motion control. Unifying capability estimation, phase-plane CBF filtering, dwell-time switching stability, and latency--instability timing windows inside a deterministic kernel ($\mathcal{H}$) with upward capability envelopes $\mathcal{E}(t)$ decouples semantic preview from physical safety. Analysis and 27-DOF CarSim~2019.0 ablations, generalization sweeps, Monte Carlo latency trials, and live LLM audits confirm $0/60$ spin-outs (vs.\ $40.0\%\text{--}70.0\%$ without a harness), $|\beta|_{\max}\le 2.39^\circ$ in paired ablations ($4.09^\circ$ under live LLMs), collision-free in-lane passage across all paired benchmarks and $6/7$ sweeps (preserving stability at $20\,\text{m/s}$ and during one live-LLM off-lane excursion), and zero ABS, CBF, or fallback intervention on nominal dry asphalt.

Future work will integrate camera-based vision-language perception in place of injected friction priors and validate ChassisHarness on proving-ground test vehicles.

\bibliographystyle{IEEEtran}
\bibliography{refs_tiv}

\vskip -2\baselineskip plus -1fil
\begin{IEEEbiography}[{\includegraphics[width=1in,height=1.25in,clip,keepaspectratio]{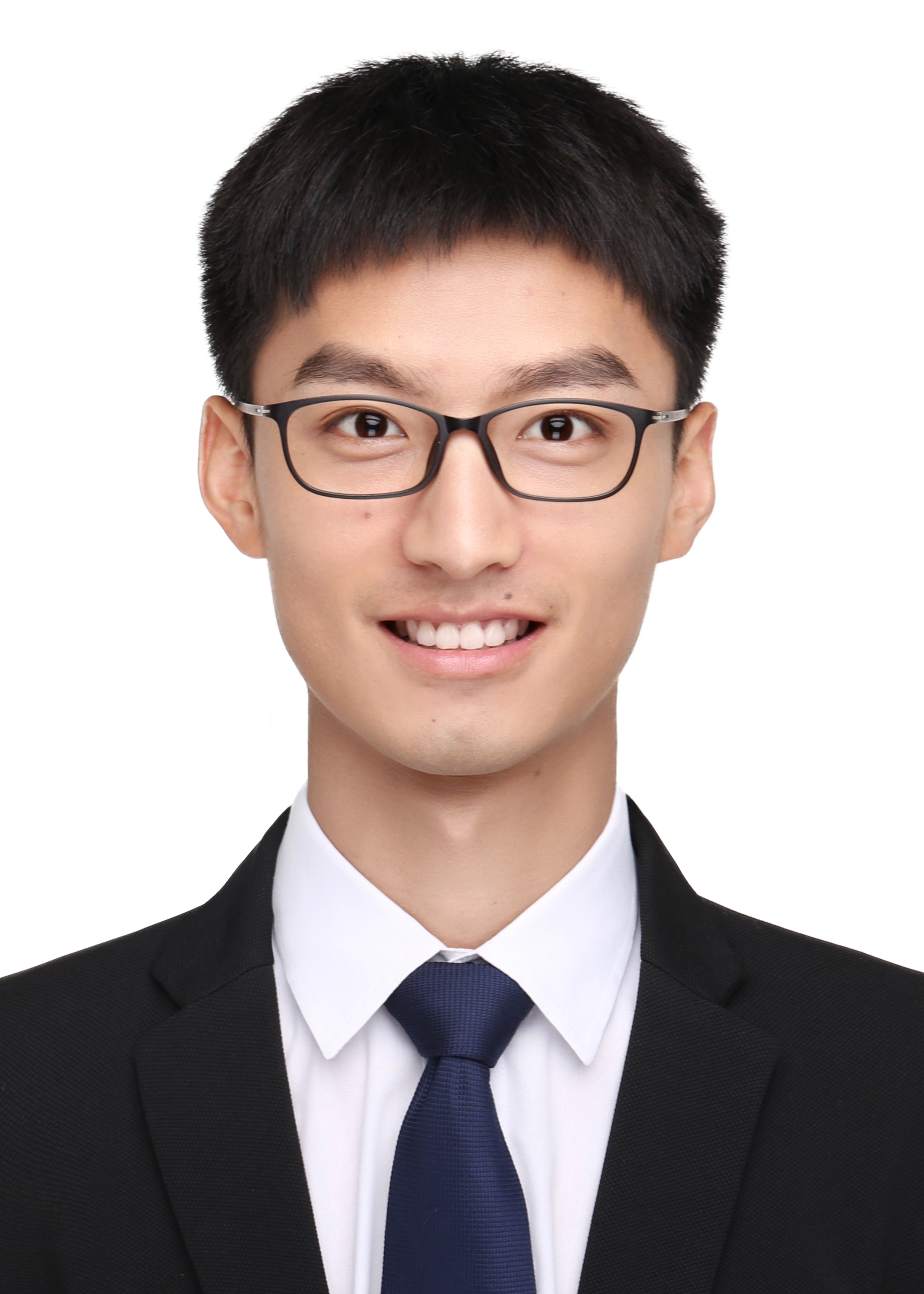}}]{Yuan Ji}
received the B.S. degree in mechanical design and automation from Zhejiang University, Hangzhou, China, in 2018, and the Ph.D. degree in power engineering and engineering thermophysics from the School of Vehicle and Mobility, Tsinghua University, Beijing, China, in 2023. He is currently a Research Fellow with the School of Mechanical and Aerospace Engineering, Nanyang Technological University, Singapore. His research interests include mobile robot navigation, exploration, multi-robot coordination, fault-tolerant control, and robust and safe reinforcement learning.
\end{IEEEbiography}

\vskip -2\baselineskip plus -1fil
\begin{IEEEbiography}[{\includegraphics[width=1in,height=1.25in,clip,keepaspectratio]{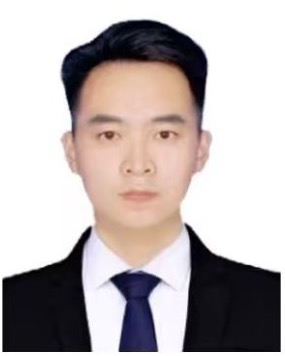}}]{Ruihai Ma}
received the Ph.D. degree in electrical engineering from the University of Chinese Academy of Sciences, Beijing, China, in 2021. He is currently an Assistant Researcher with the School of Vehicle and Mobility, Tsinghua University, Beijing, China. His research interests include brake-by-wire systems and intelligent control of vehicle chassis.
\end{IEEEbiography}

\vskip -2\baselineskip plus -1fil
\begin{IEEEbiography}[{\includegraphics[width=1in,height=1.25in,clip,keepaspectratio]{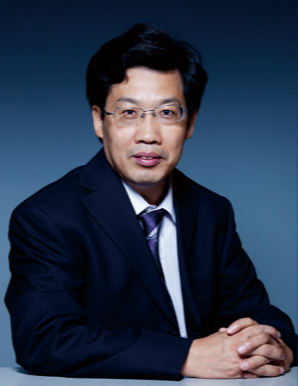}}]{Junzhi Zhang}
received the B.E., M.S., and Ph.D. degrees from Jilin University of Technology, Changchun, China, in 1992, 1995, and 1997, respectively. He was a Research Associate (1998--1999) before joining Tsinghua University in 1999, where he founded the Hybrid Powertrain Systems Laboratory and is currently a Full Professor with the School of Vehicle and Mobility. He is a Fellow of China-SAE and leads the Intelligent Chassis Working Group. He has authored over 50 peer-reviewed papers and holds 20 patents. His research interests include electric vehicle modeling, advanced control, and fault-tolerant control for intelligent vehicles.
\end{IEEEbiography}

\vskip -2\baselineskip plus -1fil
\begin{IEEEbiography}[{\includegraphics[width=1in,height=1.25in,clip,keepaspectratio]{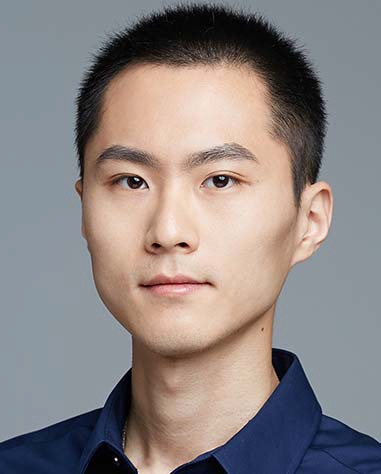}}]{Chen Lv (Senior Member, IEEE)}
received the Ph.D. degree from Tsinghua University, Beijing, China, in 2016. He was a joint Ph.D. researcher at the University of California, Berkeley, USA (2014--2015), and a Research Fellow at Cranfield University, UK (2016--2018). He is currently an Associate Professor with the School of Mechanical and Aerospace Engineering and Cluster Director for Future Mobility Solutions, Nanyang Technological University, Singapore. His research focuses on intelligent vehicles, automated driving, human--machine systems, and cyber--physical systems. He has authored two books, over 100 papers, and 12 patents, and serves as an Associate Editor for the IEEE T-ITS, IEEE TVT, and IEEE T-IV. His honors include the Tsinghua Outstanding Doctoral Thesis Award, the IEEE IV Best Workshop/Special Session Paper Award, the Automotive Innovation Best Paper Award, the CVPR 2021 Waymo Open Dataset Challenge winner, and the Machines Young Investigator Award.
\end{IEEEbiography}

\end{document}